\documentclass{article}
\usepackage[preprint]{neurips_2026}
\usepackage[utf8]{inputenc}
\usepackage[T1]{fontenc}
\usepackage{microtype}
\usepackage{amsmath,amssymb,amsfonts,mathtools,bm}
\usepackage{graphicx}
\usepackage[dvipsnames,table]{xcolor}
\usepackage{booktabs,multirow,makecell,tabularx,array}
\usepackage{url,hyperref}
\usepackage{tikz}
\usetikzlibrary{arrows.meta,positioning,calc,fit}
\usepackage{caption}
\usepackage{subcaption}
\usepackage{placeins}
\usepackage{enumitem}
\usepackage{etoc}
\usepackage{pifont}
\usepackage[separate-uncertainty=true]{siunitx}
\usepackage[most]{tcolorbox}
\tcbuselibrary{skins,breakable}
\usepackage{amsthm}
\definecolor{proofbar}{RGB}{225,225,225}
\definecolor{theorembar}{RGB}{128,0,128}
\definecolor{propositionbar}{RGB}{0,100,0}
\definecolor{definitionbar}{RGB}{0,0,200}
\definecolor{lemmabar}{RGB}{255,140,0}
\definecolor{corollarybar}{RGB}{204,153,255}
\definecolor{remarkbar}{RGB}{0,139,139}
\definecolor{assumptionbar}{RGB}{178,34,34}
\tcbset{mybarstyle/.style={enhanced,sharp corners,breakable,
  frame hidden,interior hidden,boxrule=0pt,leftrule=2pt,
  borderline west={2pt}{0pt}{#1},
  left=6pt,right=0pt,top=0pt,bottom=0pt,before skip=7pt,after skip=7pt}}
\theoremstyle{plain}
\newtheorem{theorem}{Theorem}[section]
\newtheorem{proposition}[theorem]{Proposition}

\theoremstyle{definition}
\theoremstyle{remark}
\tcolorboxenvironment{theorem}{mybarstyle=theorembar}
\tcolorboxenvironment{proposition}{mybarstyle=propositionbar}
\tcolorboxenvironment{lemma}{mybarstyle=lemmabar}
\tcolorboxenvironment{corollary}{mybarstyle=corollarybar}
\tcolorboxenvironment{definition}{mybarstyle=definitionbar}
\tcolorboxenvironment{remark}{mybarstyle=remarkbar}
\tcolorboxenvironment{assumption}{mybarstyle=assumptionbar}
\tcolorboxenvironment{proof}{mybarstyle=proofbar}

\hypersetup{
  colorlinks=true,linkcolor=MidnightBlue,citecolor=MidnightBlue,urlcolor=MidnightBlue,
  pdftitle={Sheaf-Based Geometric Transport for Structure-Based Drug Design},
  pdfauthor={Alessio Borgi, Mario Severino, Andrea Rubbi, Pietro Li\`o},
  pdfsubject={Pocket-conditioned molecular generation with equivariant sheaf neural networks}
}
\graphicspath{{figures/}}
\newcommand{\figurepanel}[4]{%
  \begin{subfigure}[t]{#1}\centering
  \includegraphics[width=\linewidth,#2]{#3}%
  \caption{#4}\end{subfigure}}
\newcommand{\panelsubcaption}[2]{%
  \begin{subfigure}[t]{#1}\caption{#2}\end{subfigure}}
\newcommand{\svgfigurepanel}[3]{%
  \begin{subfigure}[t]{#1}\centering
  \reflectbox{\includegraphics[width=\linewidth,angle=180]{#2}}%
  \caption{#3}\end{subfigure}}
\newcommand{\relativecell}[2]{\makecell{#1\\[-1pt]{\tiny$(#2\%)$}}}
\newcommand{\R}{\mathbb{R}}
\newcommand{\SO}{\mathrm{SO}}
\newcommand{\OO}{\mathrm{O}}
\newcommand{\EE}{\mathrm{E}}

\newcommand{\veps}{\bm{\epsilon}}
\newcommand{\vv}{\bm{v}}
\newcommand{\projpara}{P^{\parallel}_{ij}}
\newcommand{\projperp}{P^{\perp}_{ij}}
\newcommand{\pocket}{\mathcal{P}}
\newcommand{\ligand}{\mathcal{L}}

\setlist[itemize]{leftmargin=*,topsep=2pt,itemsep=1pt}
\title{Sheaf-Based Geometric Transport for \\Structure-Based Drug Design}
\author{%
    \parbox{0.95\textwidth}{%
        \centering
        \textbf{Alessio Borgi}$^{1,2}$%
        \thanks{Equal contribution. Authors Contacts: Alessio Borgi:
        \texttt{alessio.borgi@uniroma1.it},
        \texttt{ab3352@cam.ac.uk}, Mario Severino: 
        \texttt{ms3413@cam.ac.uk}, Andrea Rubbi: 
        \texttt{ar2232@cam.ac.uk}.}
        \quad
        \textbf{Mario Severino}$^{1,*}$
        \quad
        \textbf{Andrea Rubbi}$^{1,3,*}$
        \quad
        \textbf{Pietro Li\`o}$^{1}$ \\[6pt]
        {\normalfont\small
        $^{1}$Department of Computer Science and Technology,
        University of Cambridge, Cambridge, UK \\[2pt]
        $^{2}$Department of Computer, Control and Management Engineering,\\
        Sapienza University of Rome, Rome, Italy \\[2pt]
        $^{3}$Wellcome Sanger Institute, Wellcome Genome Campus,
        Hinxton, UK
        }
    }
}
\begin{document}
\maketitle
\begin{abstract}
Structure-based drug design (SBDD) requires generative models that produce chemically plausible molecules while capturing the geometric constraints imposed by a target protein pocket. While equivariance ensures that molecular representations transform consistently under rigid motions, it does not prescribe how geometric information is communicated between interacting atoms. Equivariant Graph Neural Networks (EGNNs) encode such interactions primarily through invariant messages and displacement-based coordinate updates, motivating a richer mechanism for directional information propagation.
To this end, we introduce \textsc{Gen-ESNN}, a pocket-conditioned molecular generative framework that integrates Equivariant Sheaf Neural Networks into diffusion and flow matching. Our approach learns edge-dependent transport operators that act separately on radial and tangential vector components, enabling geometry-dependent propagation and aggregation of directional information while preserving equivariance. We establish sufficient conditions
for conditional equivariance and isolate the contribution of
learned transport through approximately parameter-matched
comparisons with EGNNs and their identity-transport sheaf
counterparts.
Across four experimental settings spanning two generative
formulations on full-atom and $C_\alpha$-only resolutions, \textsc{Gen-ESNN} improves across all seven primary metrics, reducing intraligand steric clashes by 43--81\%. Comparisons with identity transport further demonstrate improvements in steric validity, bond-angle distributions, protein--ligand interaction recovery and drug-likeness.
These results suggest that the effectiveness of equivariant
generative models depends not only on the symmetries they
respect, but also on the mechanisms through which geometric
information is exchanged, positioning learned geometric
transport as a promising inductive bias for molecular generation.
\end{abstract}
\begin{figure}[t]
\centering
\includegraphics[width=\linewidth]{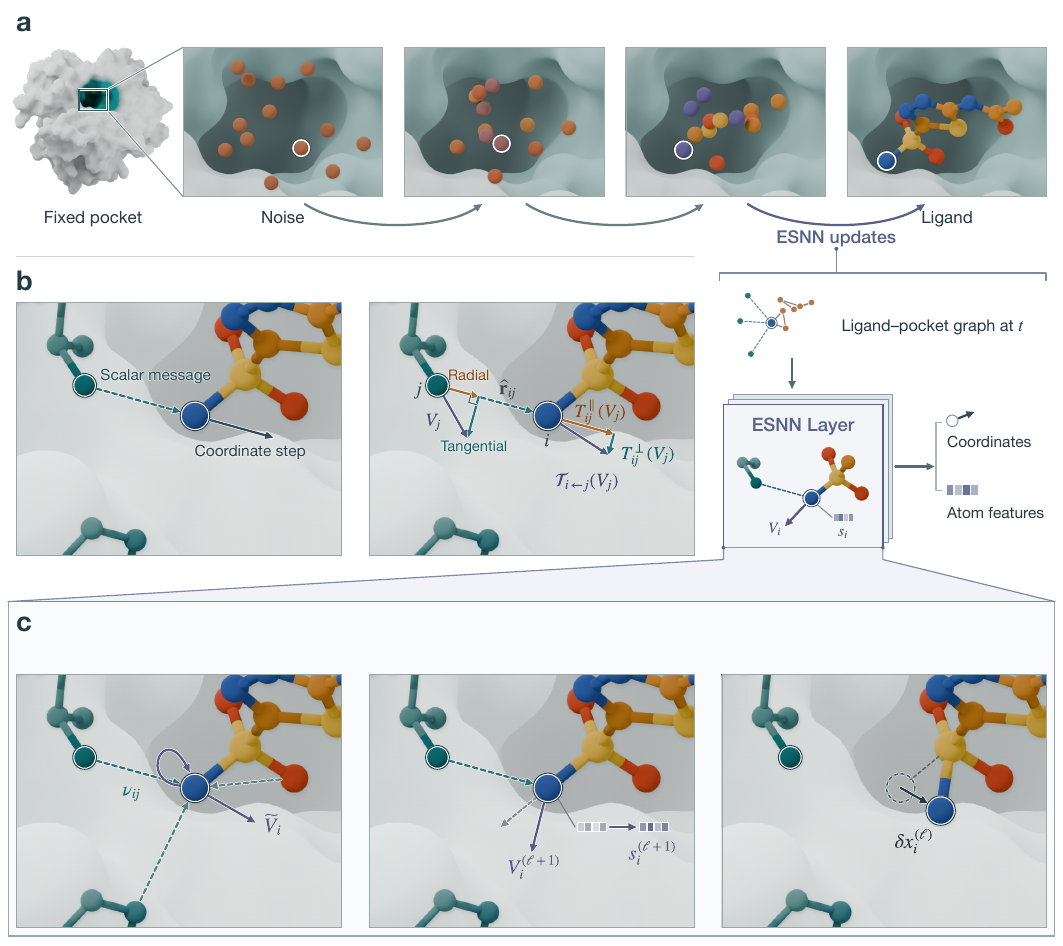}
\caption{
\textbf{\textsc{Gen-ESNN} Framework.}
\emph{(a) Pocket-conditioned Generation.}
Starting from noise, \textsc{Gen-ESNN} progressively refines 
ligand coordinates and atom features through equivariant 
updates, conditioned on the geometry and chemical environment 
of a fixed protein pocket. The same architectural framework 
supports both diffusion and flow matching.
\emph{(b) From Equivariant Message Passing to Learned 
Equivariant Geometric Transport.} While EGNN propagates invariant scalar messages and updates coordinates along interatomic directions, ESNN maintains 
directional vector representations and learns how to 
transform them across interactions. Specifically, the vector 
features $V_j$ of a neighbouring atom $j$ are decomposed into 
radial and tangential components relative to the interatomic 
axis $\hat{r}_{ij}$, independently transformed through 
learnable transport operators, and recombined into a 
geometry-adapted message $\mathcal{T}_{i\leftarrow j}(V_j)$.
\emph{(c) Equivariant Sheaf Message Passing.}
Each ESNN layer performs three operations: 
(\textit{left}) Attention-weighted aggregation of transported 
vector features, where $\nu_{ij}$ determines the importance 
of each interaction; 
(\textit{middle}) Updates of scalar and vector representations 
$s_i^{(\ell+1)}$ and $V_i^{(\ell+1)}$; and 
(\textit{right}) an Equivariant coordinate update 
$\delta x_i^{(\ell)}$, with receptor coordinates kept fixed.
By decoupling how much information is propagated from how 
it is geometrically transformed, \textsc{Gen-ESNN} introduces 
an explicit mechanism for learning direction-dependent 
interactions during molecular generation.
}
\label{fig:linked-layer}
\end{figure}

\section{Introduction}\label{sec:intro}

Designing molecules that bind to a target protein
requires exploring a vast chemical space under complex
biological, chemical and physical constraints
\citep{reymond2015chemical}.
Generative models offer a means of navigating this space by
conditioning molecular design on desired properties or
biological targets
\citep{gomez2018automatic,du2024machine}. In structure-based drug design (SBDD), the
geometry and chemical environment of protein binding pockets
guide the generation of candidate ligands
\citep{anderson2003process}.
Generative models must therefore produce molecules that
simultaneously exhibit plausible internal conformations and
geometric compatibility with the surrounding protein
environment \citep{peng2022pocket2mol,schneuing2024diffsbdd}.
These requirements need not improve together: favourable
docking can coexist with molecular strain or steric conflicts,
and subsequent relaxation can alter both geometry and molecular
interactions
\citep{harris2023posecheck,buttenschoen2024posebusters,baillif2024genbench3d}. Meeting these requirements depends on modelling
the distance- and orientation-dependent geometric relationships
governing intramolecular and protein--ligand interactions.

Equivariant generative models provide a principled framework
for addressing this problem. In particular, pocket-conditioned
diffusion jointly refines ligand coordinates and atom features
within a fixed receptor context
\citep{schneuing2024diffsbdd,guan2023targetdiff}.
However, while equivariance constrains how representations
transform under rigid motions, it does not prescribe how
geometric information should be communicated between interacting
atoms. Equivariant Graph Neural Networks (EGNNs) employ invariant
messages and displacement-based coordinate updates
\citep{satorras2021egnn}, while scalar--vector architectures
additionally maintain directional hidden representations
\citep{schutt2021painn,jing2021gvp}. A complementary architectural choice concerns
how these directional representations are transformed as they
are propagated between interacting atoms. Cellular sheaves
provide a natural framework for modelling such transformations
by associating nodes with local representation spaces and
equipping graph interactions with maps that relate these spaces.
Equivariant Sheaf Neural Networks (ESNNs)
\citep{borgi2026esnn} extend this perspective to geometric
representations through learnable, matrix-valued transport
operators that respect the underlying spatial symmetries.
These operators complement interaction weighting by allowing
the geometric transformation of neighbouring features to
depend on the local interaction. In molecular systems, the
interatomic axis provides a natural reference for distinguishing
directional information parallel and perpendicular to each
interaction.

Recent studies have highlighted the importance
of distinguishing learned sheaf transport from the inductive
biases of the surrounding architecture
\citep{hernandez2026necessity,fiorini2026benchmarking}. These observations motivate the central question
of this work: does learning geometry-dependent transport
provide additional benefits for equivariant molecular generation
beyond those afforded by an identity-transport backbone?
To address this question, we introduce \textsc{Gen-ESNN},
a sheaf-based generative framework for structure-based drug
design that extends ESNN to pocket-conditioned
diffusion and flow matching
(Figure~\ref{fig:linked-layer}). In its most powerful configuration,
\textsc{Gen-ESNN} decomposes directional features into radial
and tangential components and applies context-dependent
transformations to each before attention-weighted aggregation, allowing geometric messages to adapt to
local molecular interactions while preserving equivariance. 

To distinguish the contribution of learned
transport from that of the underlying architecture, we
compare EGNN, ESNN-Identity and ESNN-RadTan at approximately
matched parameter counts across four three-seed experimental
studies, spanning diffusion and flow matching with both
coarse-grained $C_\alpha$ and full-atom receptor representations.
Across these settings, ESNN-RadTan achieves
favourable mean differences over EGNN in all 28 setting--metric
combinations, with statistically significant improvements
replicated across all three seeds in 26 of them,
reducing intra-ligand clash fractions by 43--81\%.
Direct comparisons against identity transport further reveal
consistent improvements in intra-ligand clashes, bond-angle divergence,
interaction recovery and drug-likeness under full-atom diffusion
and $C_\alpha$ flow matching. Learned transport yields more consistent improvements in molecular geometry than in docking performance. Taken together, these findings support the use of geometry-dependent transport as an effective inductive bias for equivariant molecular generation. 

\noindent\textbf{Contributions.} Our main contributions are twofold:
\begin{itemize}

    \item \emph{Sheaf-Based Equivariant Molecular Generation.}
    We introduce \textsc{Gen-ESNN}, a unified framework for
    pocket-conditioned molecular generation that incorporates
    learnable geometric transport into both diffusion and flow
    matching. We establish sufficient conditions for the
    conditional equivariance of both generative formulations
    (\S\ref{sec:method}).

    \item \emph{Learnable Geometric Transport as an
    Architectural Inductive Bias.}
    ESNN-RadTan reduces intra-ligand clashes by 43--81\%
    relative to EGNN. Comparisons with identity transport
    demonstrate further improvements in molecular geometry,
    interaction recovery and drug-likeness under full-atom
    diffusion and $C_\alpha$ flow matching. Ablations clarify
    the contributions of transport and aggregation mechanisms.

\end{itemize}
\section{Related Work}\label{sec:related}

\noindent\textbf{Structure-Based Molecular Generation.}
Autoregressive models, such as Pocket2Mol and ResGen, construct
ligands sequentially within protein pockets
\citep{peng2022pocket2mol,resgen2023}, whereas equivariant
diffusion models, including DiffSBDD and TargetDiff, jointly
generate molecular coordinates and atom identities through
iterative denoising
\citep{schneuing2024diffsbdd,guan2023targetdiff}.
MolCRAFT employs a Bayesian flow network in a unified
continuous parameter space \citep{qu2024molcraft}.
Flow matching provides an alternative formulation for learning
continuous generative dynamics \citep{lipman2023flowmatching},
with molecular applications including Equivariant Flow Matching
and SemlaFlow \citep{song2023equifm,irwin2025semlaflow},
and extensions to structure-conditioned ligand generation
such as FLOWR \citep{cremer2026flowr}.
We investigate learned geometric transport within both
diffusion and flow matching.

\noindent\textbf{Equivariant Geometric Learning.}
EGNNs employ invariant messages and displacement-based
coordinate updates \citep{satorras2021egnn}, whereas PaiNN
and GVP explicitly maintain scalar and vector representations
\citep{schutt2021painn,jing2021gvp}.
The latter paradigm also underlies molecular generative
architectures such as SemlaFlow and FLOWR, discussed above.
Other approaches, including Tensor Field Networks and
SE(3)-Transformers, employ higher-order geometric
representations and equivariant interaction kernels
\citep{thomas2018tensor,fuchs2020se3}.
\textsc{Gen-ESNN} complements scalar--vector representations
with learned, edge-dependent geometric transport.

\noindent\textbf{Sheaf Neural Networks and Learnable Transport.}
Sheaf neural networks generalise graph propagation through
local vector spaces and restriction maps
\citep{hansen2020sheaf,bodnar2022neural, braithwaite2026hetsheaf}.
Subsequent works have integrated learnable
sheaf transformations with attention mechanisms
\citep{barbero2022attention,ali2026heads} and established
a unified formulation of sheaf architectures through local
message passing \citep{borgi2026sheafmpnn}.
ESNNs extend learnable transport to directional representations
through matrix-valued geometric operators that
preserve Euclidean equivariance \citep{borgi2026esnn}.
Building on recent investigations into
learnable restriction maps and architectural inductive biases
\citep{hernandez2026necessity,fiorini2026benchmarking},
we examine the role of learned transport
in conditional molecular generation. An extended discussion is provided in Appendix~\ref{app:related}.

\section{Background and Problem Formulation}\label{sec:background}

Before defining \textsc{Gen-ESNN}, we first formalise the pocket-conditioned molecular generation task and introduce the generative and geometric foundations.

\noindent\textbf{Pocket-Conditioned Molecular Generation.}
Let $\pocket=\{(p_j,a_j)\}_{j=1}^{N_P}$ denote a receptor
pocket and $\ligand=\{(x_i,h_i)\}_{i=1}^{N_L}$ a ligand,
where $p_j,x_i\in\R^3$ are spatial coordinates and
$a_j,h_i$ encode receptor attributes and ligand atom
identities, respectively. We consider two
resolutions of receptor conditioning:
coarse-grained $C_\alpha$ and full-atom representations,
with receptor nodes corresponding to residues and atoms,
respectively (Figure~\ref{fig:receptor-representations}). The objective of structure-based molecular generation is to learn the conditional distribution
$p_\theta(\ligand\mid\pocket)$ over ligand composition
and geometry, with the receptor coordinates held fixed
throughout generation. For variable-size ligands, this
distribution admits the decomposition:
\begin{equation}\label{eq:conditional-generation}
p_\theta(\ligand\mid\pocket)
=
p(N_L\mid\pocket)\,
p_\theta(\ligand\mid\pocket,N_L),
\end{equation}
where $p(N_L\mid\pocket)$ determines the ligand atom count.
Ligand atom features are represented continuously during
generation and discretised at the output, with molecular bonds subsequently reconstructed from the generated typed atomic coordinates. A fundamental requirement is that the generated distribution respects the geometric symmetries of the underlying molecular system. Let $g=(Q,\tau)$ denote a rigid transformation
acting on spatial coordinates as $x\mapsto Qx+\tau$, where
$Q$ is an orthogonal transformation and $\tau\in\R^3$,
with molecular identities left unchanged. For any such $g$ in the chosen symmetry group and a measurable ligand event $A$, conditional equivariance
requires:
\begin{equation}\label{eq:conditional-equivariance}
p_\theta(gA\mid g\pocket)=p_\theta(A\mid\pocket).
\end{equation}
Transforming the receptor pocket therefore
induces the corresponding transformation of the generated
ligand distribution.

\noindent\textbf{Diffusion and Flow Matching.}
We represent the ligand state as $z=(X,H)$, with
$X\in\R^{N_L\times 3}$ denoting ligand
coordinates in a common centred reference frame with the
receptor and $H\in\R^{N_L\times d_h}$ denoting continuous
atom features of dimension $d_h$. Let $z_{\mathrm{data}}$
and $z_{\mathrm{noise}}$ denote a molecular data sample
and a Gaussian noise sample, respectively. We consider the two main generative formulations based on noise prediction and velocity prediction: Diffusion and Flow Matching. 

\noindent\emph{Diffusion.}
Denoising diffusion probabilistic models define a forward
corruption process that progressively perturbs molecular
coordinates and features with Gaussian noise
\citep{ho2020ddpm,schneuing2024diffsbdd}. Under a
variance-preserving formulation:
\begin{equation}\label{eq:forward}
q(z_t\mid z_{\mathrm{data}})
=
\mathcal N(
\alpha_t z_{\mathrm{data}},\sigma_t^2 I),
\qquad
z_t=\alpha_t z_{\mathrm{data}}+\sigma_t\veps,
\end{equation}
where $\veps$ is standard Gaussian noise and
$\alpha_t,\sigma_t$ determine the noise schedule,
with $\alpha_t^2+\sigma_t^2=1$.
Here, $I$ denotes the identity on the centred state space.
A pocket-conditioned denoiser $\veps_\theta$ is trained
through the basic noise-prediction objective:
\begin{equation}\label{eq:ddpm-objective}
\mathcal L_{\rm DDPM}
=
\mathbb E_{t,\pocket,}z_{\mathrm{data}},\veps
\left[
\left\|
\veps-\veps_\theta(z_t,\pocket,t)
\right\|^2
\right].
\end{equation}
Generation starts from Gaussian noise and
proceeds through stochastic reverse diffusion transitions
parameterised by the predicted noise.
Separate feature scaling, masks and loss weights follow the
underlying DiffSBDD formulation
\citep{schneuing2024diffsbdd}.

\noindent\emph{Flow Matching.}\label{sec:fm}
Flow matching instead learns a time-dependent velocity
field that transports samples from a source distribution
to a target distribution
\citep{lipman2023flowmatching,tong2024cfm}.
For $z_{\mathrm{noise}}$ and $z_{\mathrm{data}}$ sampled independently conditional on the receptor pocket and ligand size, we consider the
linear interpolant:
\begin{equation}\label{eq:fm-path}
z_t=(1-t)z_{\mathrm{noise}}+tz_{\mathrm{data}},
\qquad t\sim\mathcal U[0,1],
\end{equation}
with conditional velocity target
$z_{\mathrm{data}}-z_{\mathrm{noise}}$. The corresponding
training objective is:
\begin{equation}\label{eq:fm}
\mathcal L_{\rm FM}
=
\mathbb E_{t,\pocket,}z_{\mathrm{noise}},z_{\mathrm{data}}
\left[
\left\|
\vv_\theta(z_t,\pocket,t)
-
(z_{\mathrm{data}}-z_{\mathrm{noise}})
\right\|^2
\right].
\end{equation}
Sampling is performed by integrating the ordinary
differential equation:
\begin{equation}\label{eq:fm-ode}
\frac{d z_t}{dt}
=
\vv_\theta(z_t,\pocket,t),
\qquad z_{t=0}=z_{\mathrm{noise}},
\end{equation}
from $t=0$ to $t=1$ using fixed-step Euler
integration.

\noindent\textbf{Cellular Sheaves and Geometric Transport.}
Given a graph $G=(\mathcal V,\mathcal E)$, a cellular sheaf $\mathcal F$ associates
vector spaces $\mathcal F(i)$ and $\mathcal F(e)$ with nodes and edges, together with linear restriction maps $\rho_{i\to e}:\mathcal F(i)\to\mathcal F(e)$
for every incident node--edge pair. The sheaf coboundary $\delta$ compares
restricted node features in their common edge space.
With inner products on these spaces, the associated
sheaf Laplacian $L_{\mathcal F}=\delta^*\delta$ induces off-diagonal
interactions of the form $-\rho_{i\to e}^*\rho_{j\to e}$, relating neighbouring representations through the common edge space \citep{hansen2020sheaf,bodnar2022neural}.
ESNNs \citep{borgi2026esnn} build on this construction by directly
parameterising equivariant node-to-node transport operators $\mathcal T_{i\leftarrow j}: \mathcal F(j)\to\mathcal F(i)$. In \textsc{Gen-ESNN}, they act on the vector components of local molecular representations.

\section{\textsc{Gen-ESNN}: Sheaf-Based Equivariant Molecular Generation}
\label{sec:method}

\textsc{Gen-ESNN} integrates learnable geometric
transport into pocket-conditioned molecular generation,
using a shared equivariant architecture to parameterise
the denoiser in diffusion and the velocity field in flow
matching (Figure~\ref{fig:linked-layer}).

\noindent\textbf{Architecture Overview.} 
At each generative time $t$, we construct a molecular
interaction graph
$G_t=(\mathcal V_t,\mathcal E_t)$ comprising ligand and
receptor nodes, with edges encoding ligand--ligand,
receptor--receptor and ligand--receptor interactions. Graph connectivity remains fixed within
each network evaluation, while geometric edge features
are recomputed at each message-passing layer from the
updated coordinates. Each node $i$ maintains a scalar--vector representation:
\begin{equation}\label{eq:stalk}
\mathcal F(i)
=
\R^{c_s}\oplus(\R^3\otimes\R^{c_v}),
\qquad
(s_i,V_i)\in\mathcal F(i),
\quad V_i\in\R^{3\times c_v},
\end{equation}
where $c_s$ and $c_v$ denote the numbers of scalar and
vector channels, respectively. These representations
are accompanied by spatial coordinates $x_i\in\R^3$.
Under a rigid transformation $g=(Q,\tau)$
in the chosen symmetry group, the node
representations transform according to:
\begin{equation}\label{eq:node-action}
x_i\mapsto Qx_i+\tau,\qquad
s_i\mapsto s_i,\qquad
V_i\mapsto QV_i.
\end{equation}
In the centred coordinate frame used during generation,
the induced coordinate action is $x_i\mapsto Qx_i$
(Appendix~\ref{app:proof}).
Here, scalar features encode invariant information, whereas
vector channels retain directional information across
successive message-passing layers.
Scalar features are initialised from
molecular attributes and time embeddings. In the absence
of native directional features, vector channels are
initialised from centred geometric inputs through
equivariant channel transformations.

\subsection{Learnable Geometric Transport}
\label{sec:radial-tangential}

\textsc{Gen-ESNN} adopts the family of
equivariant transport operators introduced by ESNN
\citep{borgi2026esnn}. Our main experiments focus on
Radial-Tangential transport, which independently transforms radial
and tangential vector components relative to the
interatomic axis. For a directed edge $j\to i$, let
$r_{ij}=x_i-x_j\neq 0$ and
$\widehat r_{ij}=r_{ij}/\|r_{ij}\|$.
The relative displacement induces two complementary
orthogonal projectors:
\begin{equation}\label{eq:projectors}
\projpara=\widehat r_{ij}\widehat r_{ij}^{\top},
\qquad
\projperp=I_3-\projpara,
\end{equation}
onto the interatomic axis and its perpendicular plane,
respectively. These decompose the neighbouring
vector features into radial and tangential components,
$V_j=\projpara V_j+\projperp V_j$. Let $c_{ij}$ denote an interaction context invariant under the chosen symmetry group, comprising interatomic distances, time embeddings,
scalar node features and invariant vector contractions,
such as
$\langle V_i^{(a)},\widehat r_{ij}\rangle$. In the full-atom configuration, the
interaction context also includes a geometric pseudoscalar
that is invariant under rotations, and changes sign under
reflections, allowing the network to distinguish local
geometric handedness. The \emph{Radial-Tangential} transport operator is given by:
\begin{equation}\label{eq:transport}
\mathcal T_{i\leftarrow j}(V_j)
=
\projpara V_jM^\parallel_{ij}
+
\projperp V_jM^\perp_{ij},
\end{equation}
where the context-dependent channel transformations are
parameterised as:
\begin{equation}\label{eq:transport-parameterisation}
M^\bullet_{ij}
=
W^\bullet
\operatorname{diag}(g^\bullet(c_{ij})),
\qquad
\bullet\in\{\parallel,\perp\},
\end{equation}
with $W^\bullet\in\R^{c_v\times c_v}$ learnable channel
mixing matrices and $g^\bullet$ invariant gating functions producing
$c_v$ channel coefficients.
The projectors act on Cartesian components and the learned
matrices on vector channels, allowing independent radial
and tangential modulation.
For a single vector channel $v\in\R^3$,
the operator reduces to:
\begin{equation}\label{eq:single-channel-transport}
\mathcal T(v)
=
\alpha_{ij}v_\parallel+\beta_{ij}v_\perp.
\end{equation}
Unlike scalar weighting, distinct radial
and tangential coefficients can change the direction
of the vector message.
Transport is linear for a fixed interaction context,
while context-dependent gating makes the overall layer
nonlinear. When relative displacement is the only
covariant conditioning input, the radial--tangential
decomposition gives the general spatial form of linear
$\OO(3)$-equivariant vector transport \citep{borgi2026esnn}.
Additional spatial terms are admissible under
$\SO(3)$ symmetry or with further covariant inputs
(Appendix~\ref{app:transport-proof}).

\noindent\textbf{Identity Transport.}
The identity-transport variant sets
$\mathcal T_{i\leftarrow j}(V_j)=V_j$,
retaining scalar--vector representations and attention
while removing learned edge-dependent transformations.
Alternative transport parameterisations are evaluated
in Appendix~\ref{app:ablations}.

\subsection{From Geometric Transport to Molecular Updates}
\label{sec:message-passing}
Each \textsc{Gen-ESNN} layer transports neighbouring vector
features, combines them through invariant attention, and
updates molecular representations and ligand coordinates
(Figure~\ref{fig:layer}). 

\noindent\textbf{Attention-Weighted Transport.}
For each receiving node $i$, the invariant interaction
context $c_{ij}$ determines attention weights normalised
over its neighbours and self-interaction:
\begin{equation}\label{eq:attention}
\nu_{ij}
=
\frac{
\exp(\phi_{\rm att}(c_{ij}))
}{
\sum_{k\in\mathcal N(i)\cup\{i\}}
\exp(\phi_{\rm att}(c_{ik}))
}.
\end{equation}
These weights modulate the transported vector features:
\begin{equation}\label{eq:aggregation}
\widetilde V_i
=
\sum_{j\in\mathcal N(i)}
\nu_{ij}\mathcal T_{i\leftarrow j}(V_j)
+
\nu_{ii}V_i,
\end{equation}
where $c_{ii}$ encodes the self-interaction.
Attention controls the contribution of each neighbour,
while $\mathcal T_{i\leftarrow j}$ determines how its
directional features enter the receiving representation.
In the multi-head formulation, transport and aggregation
are performed independently within each head, and the
resulting representations are then combined.

\noindent\textbf{Updating Molecular Representations.}
Channel mixing, norm-based nonlinearities and residual
connections refine the aggregated vector features.
Vector norms and invariant contractions also inform
the scalar updates, coupling chemical context with
directional information. The updated scalar and vector
states determine the interactions in the next layer.

\noindent\textbf{Updating Ligand Coordinates.}
Alongside the feature updates, a coordinate head predicts
displacements along relative interatomic directions.
For each ligand node $i$ at layer $\ell$, we have:
\begin{equation}\label{eq:kinematic}
\delta x_i^{(\ell)}
=
\frac{1}{|\mathcal N(i)|}
\sum_{j\in\mathcal N(i)}
b\tanh(u_\theta(c_{ij}^{(\ell)}))
\widehat r_{ij}^{(\ell)},
\qquad
x_i^{(\ell+1)}
=
x_i^{(\ell)}+\delta x_i^{(\ell)}.
\end{equation}
The parameter $b$ bounds the displacement magnitude,
and nodes with empty neighbourhoods receive zero
displacement, with the receptor coordinates remaining fixed.
Graph construction, normalisation and edge conventions
are detailed in Appendix~\ref{app:implementation}. The resulting ligand representations parameterise either the noise predictor $\veps_\theta(z_t,\pocket,t)$ or the velocity field $\vv_\theta(z_t,\pocket,t)$. In both cases, coordinate outputs transform as vectors, while atom-feature outputs are invariant.

\subsection{Symmetry of the Conditional Generative Model}
\label{sec:generative-equivariance}
The symmetry of \textsc{Gen-ESNN} follows from the
transformation of its geometric transport operators
and is preserved by feature updates and sampling.
For an orthogonal transformation $Q$ in the chosen
symmetry group, the radial and tangential projectors obey:
\begin{equation}\label{eq:projector-equivariance}
P^\bullet(Qr)
=
QP^\bullet(r)Q^\top,
\qquad
\bullet\in\{\parallel,\perp\}.
\end{equation}
Because the channel transformations depend only on
invariant interaction context, this identity gives:
\begin{equation}\label{eq:transport-equivariance}
\mathcal T_{i\leftarrow j}^{\,g}(QV_j)
=
Q\mathcal T_{i\leftarrow j}(V_j),
\end{equation}
where $\mathcal T_{i\leftarrow j}^{\,g}$ is evaluated
on the transformed molecular configuration.
Invariant attention weights, scalar updates and vector
operations preserve this relation through successive
layers. Coordinate displacements transform covariantly
because they combine relative directions with invariant
coefficients. The admissible symmetry group depends on the interaction
features. A reflection-invariant context yields equivariance
under rotations and reflections. In the full-atom
configuration, reflection-sensitive features retain
$\SO(3)$ equivariance while allowing the network to
distinguish geometric handedness. These architectural properties imply conditional equivariance of the generated typed-coordinate distribution
when atom-count sampling, graph construction, coordinate
centring, initial noise and sampling operations respect
the same group action. Under these conditions, both
reverse diffusion and Euler integration satisfy
Eq.~\eqref{eq:conditional-equivariance}. The resulting model is $\EE(3)$-equivariant in the reflection-equivariant setting and
$\mathrm{SE}(3)$-equivariant in the full-atom setting.
This property also holds after molecular reconstruction
when reconstruction commutes with the group action.
Appendix~\ref{app:proof} provides the formal statements
and proofs.

\section{Experimental Evaluation}\label{sec:experiments}

Our experimental evaluation investigates the role of learnable
geometric transport in structure-based molecular generation.
Specifically, we address three complementary research questions:
\emph{(i)} Does sheaf-based geometric message passing improve
molecular generation over conventional equivariant architectures?
\emph{(ii)} To what extent do these improvements arise from
learned transport beyond the inductive biases of the underlying
architecture? \emph{(iii)} How consistently do these benefits
emerge across generative formulations and receptor resolutions?

\noindent\textbf{Experimental Design.}
To address these questions, we consider four experimental
settings, spanning diffusion and flow matching under both
coarse-grained $C_\alpha$ and full-atom receptor conditioning.
We compare three approximately parameter-matched
architectures: \emph{EGNN}, which employs invariant messages
and displacement-based coordinate updates
\citep{satorras2021egnn}; \emph{ESNN-Identity}, which retains
scalar--vector representations and attention-weighted
aggregation while adopting identity transport
$\mathcal T_{i\leftarrow j}(V_j)=V_j$; and
\emph{ESNN-RadTan}, our main configuration
of \textsc{Gen-ESNN}, which incorporates learnable,
context-dependent radial--tangential transport before
neighbourhood aggregation. RadTan and Identity share the same backbone and graph construction, with hidden widths adjusted to achieve comparable parameter counts. Their comparison assesses the
incremental contribution of learned transport, while comparisons
with EGNN additionally capture differences in representations,
aggregation and graph connectivity.

\noindent\textbf{Datasets and Training Protocol.}
We evaluate \textsc{Gen-ESNN} on Binding MOAD
\citep{hu2005bindingmoad}, using a partition disjoint with respect
to level-3 Enzyme Commission (EC) classifications,
comprising 3{,}000 validation examples and 1{,}498 evaluable
pockets from a nominal 1{,}500-pocket test split.
Both receptor representations condition
the generation of typed heavy-atom ligands. We provide detailed configurations in Appendix~\ref{app:protocol}.

\subsection{Evaluation Metrics and Statistical Analysis}

\noindent\textbf{Molecular Evaluation.}
Following recent work on molecular geometry
and validity \citep{harris2023posecheck,buttenschoen2024posebusters,
baillif2024genbench3d}, we evaluate seven primary metrics:
\emph{(i) Molecular geometry}, through intra-ligand clash
fractions, conformational strain and
bond-angle Jensen--Shannon divergence;
\emph{(ii) Protein--ligand compatibility}, through pocket
clash fractions, reference interaction fingerprint (IFP) recovery
\citep{bouysset2021prolif} and the best per-pocket AutoDock Vina score \citep{trott2010vina}; and
\emph{(iii) Drug-likeness}, through the
Quantitative Estimation of Drug-likeness (QED)
\citep{bickerton2012qed}.
Additional PoseBusters analyses assess chemical and
physical validity. Detailed metric definitions and evaluation
protocols are provided in Appendices~\ref{app:protocol} and~\ref{app:perseed}.
Diffusion PoseBusters results are excluded pending
re-evaluation; reported diffusion IFP results predate
the annotation correction described in
Appendix~\ref{app:release}.

\noindent\textbf{Pocket-Level Statistical Analysis.}
We use the receptor pocket as the statistical
unit. Docking is evaluated on 130-pocket subsets in both
flow-matching studies, while strain, interaction fingerprints
and PoseBusters checks use the first 20 accepted molecules
per pocket under the corresponding protocols. For architectures $A$ and $B$, an evaluation metric $m$ and their common set of evaluable pockets $\mathcal P_m(A,B)$, we quantify the paired effect as:
\begin{equation}\label{eq:paired-effect}
\Delta_m(A,B)
=
\operatorname{median}_{p\in\mathcal P_m(A,B)}
\left[m_p(A)-m_p(B)\right].
\end{equation}
We assess paired pocket-level differences
using Wilcoxon signed-rank tests with Holm correction 
\citep{wilcoxon1945ranking,holm1979simple}. Improvements are considered consistent when
significant in the favourable direction across all three
training seeds. For updated $C_\alpha$ diffusion and full-atom
flow matching, statistical conclusions are based on the least
favourable outcome across the relevant EGNN controls.
For full-atom flow matching, significance markers in
Table~\ref{tab:absolute} refer to a single EGNN reference model.
Absolute performance is reported as the mean and sample
standard deviation across three independent training runs.
Detailed evaluation and statistical protocols are provided
Appendix~\ref{app:perseed}.

\subsection{Geometric Improvements Across Generative Settings}
\label{sec:results}

\begin{table}[t]
\centering
\caption{\textbf{Molecular Generation under $C_\alpha$
Receptor Conditioning.}
Performance across diffusion and flow matching, reported
as mean $\pm$ sample standard deviation of pocket-level
medians over three seeds. Parentheses indicate relative
changes w.r.t.\ EGNN, \textbf{bold} denotes the best mean
within each generative formulation, and arrows denote
metrics to be minimised ($\downarrow$) or maximised
($\uparrow$). Asterisks ($^*$) indicate statistically
significant improvements over EGNN across all three seeds,
following Holm correction. Complete seed-wise statistical comparisons are provided in Appendix~\ref{app:perseed}, with flow-matching paired
effects in Table~\ref{tab:fm-perseed}.}
\label{tab:fm-absolute}
\setlength{\tabcolsep}{2.2pt}\scriptsize
\begin{tabular}{@{}lcccccc@{}}
\toprule
& \multicolumn{3}{c}{\textbf{Diffusion, $C_\alpha$ pockets}}
& \multicolumn{3}{c}{\textbf{Flow matching, $C_\alpha$ pockets}}\\
\cmidrule(lr){2-4}\cmidrule(lr){5-7}
\textbf{Metric}
& EGNN
& \makecell{ESNN\\\emph{identity}}
& \makecell{ESNN\\\emph{RadTan}}
& EGNN
& \makecell{ESNN\\\emph{identity}}
& \makecell{ESNN\\\emph{RadTan}}\\
\midrule

$\downarrow$~Vina (kcal/mol)
& $-$6.572\,\tiny$\pm$0.059
& \relativecell{$-$6.785$^{*}$\,\tiny$\pm$0.108}{-3.2}
& \relativecell{\textbf{$-$6.948}$^{*}$\,\tiny$\pm$0.080}{-5.7}
& $-$5.830\,\tiny$\pm$0.168
& \relativecell{$-$6.143$^{*}$\,\tiny$\pm$0.103}{-5.4}
& \relativecell{\textbf{$-$6.343}$^{*}$\,\tiny$\pm$0.186}{-8.8}\\

$\downarrow$~Intra-ligand clash frac.\ ($\times10^{-3}$)
& 8.41\,\tiny$\pm$2.23
& \relativecell{5.78\,\tiny$\pm$3.08}{-31.3}
& \relativecell{\textbf{2.16}$^{*}$\,\tiny$\pm$0.45}{-74.3}
& 11.81\,\tiny$\pm$2.59
& \relativecell{7.29$^{*}$\,\tiny$\pm$0.38}{-38.3}
& \relativecell{\textbf{5.27}$^{*}$\,\tiny$\pm$1.14}{-55.4}\\

$\downarrow$~Pocket clash frac.
& .3548\,\tiny$\pm$.0081
& \relativecell{.2965$^{*}$\,\tiny$\pm$.0073}{-16.4}
& \relativecell{\textbf{.2841}$^{*}$\,\tiny$\pm$.0096}{-19.9}
& .5012\,\tiny$\pm$.0052
& \relativecell{.4706$^{*}$\,\tiny$\pm$.0058}{-6.1}
& \relativecell{\textbf{.4633}$^{*}$\,\tiny$\pm$.0095}{-7.6}\\

$\downarrow$~Median strain (kcal/mol)
& 123.0\,\tiny$\pm$10.67
& \relativecell{109.0\,\tiny$\pm$26.51}{-11.4}
& \relativecell{\textbf{69.6}$^{*}$\,\tiny$\pm$6.00}{-43.4}
& 156.6\,\tiny$\pm$14.25
& \relativecell{140.6\,\tiny$\pm$10.08}{-10.2}
& \relativecell{\textbf{117.7}$^{*}$\,\tiny$\pm$15.32}{-24.8}\\

$\downarrow$~Bond-angle JS
& .3680\,\tiny$\pm$.0275
& \relativecell{.3888\,\tiny$\pm$.0447}{+5.7}
& \relativecell{\textbf{.3089}$^{*}$\,\tiny$\pm$.0181}{-16.1}
& .4101\,\tiny$\pm$.0103
& \relativecell{.4171\,\tiny$\pm$.0090}{+1.7}
& \relativecell{\textbf{.3681}$^{*}$\,\tiny$\pm$.0118}{-10.2}\\

$\uparrow$~IFP recovery
& .5385\,\tiny$\pm$.0189
& \relativecell{.5810$^{*}$\,\tiny$\pm$.0085}{+7.9}
& \relativecell{\textbf{.5994}$^{*}$\,\tiny$\pm$.0092}{+11.3}
& .5700\,\tiny$\pm$.0080
& \relativecell{.6167$^{*}$\,\tiny$\pm$.0081}{+8.2}
& \relativecell{\textbf{.6316}$^{*}$\,\tiny$\pm$.0030}{+10.8}\\

$\uparrow$~QED
& .4899\,\tiny$\pm$.0151
& \relativecell{.4815\,\tiny$\pm$.0209}{-1.7}
& \relativecell{\textbf{.5302}$^{*}$\,\tiny$\pm$.0282}{+8.2}
& .4451\,\tiny$\pm$.0162
& \relativecell{.4675$^{*}$\,\tiny$\pm$.0072}{+5.0}
& \relativecell{\textbf{.5005}$^{*}$\,\tiny$\pm$.0163}{+12.4}\\

\bottomrule
\end{tabular}
\end{table}
\begin{table}[t]
\centering
\caption{\textbf{Molecular Generation under Full-Atom
Receptor Conditioning.}
Performance across diffusion and flow matching, reported
as mean $\pm$ sample standard deviation over three seeds.
Parentheses indicate relative changes w.r.t.\ EGNN,
\textbf{bold} denotes the best mean within each generative
formulation, and arrows denote metrics to be minimised
($\downarrow$) or maximised ($\uparrow$).
Asterisks ($^*$) indicate statistically significant
improvements over EGNN across all three seeds, following
Holm correction, using seed-matched EGNN controls for
diffusion and EGNN seed 42 for flow matching. Complete statistical comparisons are provided in
Appendices~\ref{app:perseed} and~\ref{app:fafm}.}
\label{tab:absolute}
\setlength{\tabcolsep}{2.2pt}\scriptsize
\begin{tabular}{@{}lcccccc@{}}
\toprule
& \multicolumn{3}{c}{\textbf{Diffusion, full-atom pockets}}
& \multicolumn{3}{c}{\textbf{Flow matching, full-atom pockets}}\\
\cmidrule(lr){2-4}\cmidrule(lr){5-7}
\textbf{Metric}
& EGNN
& \makecell{ESNN\\\emph{identity}}
& \makecell{ESNN\\\emph{RadTan}}
& EGNN
& \makecell{ESNN\\\emph{identity}}
& \makecell{ESNN\\\emph{RadTan}}\\
\midrule

$\downarrow$~Vina best-of-50 (kcal/mol)
& $-$8.31\,\tiny$\pm$0.15
& \relativecell{\textbf{$-$8.95}$^{*}$\,\tiny$\pm$0.04}{-7.7}
& \relativecell{$-$8.88$^{*}$\,\tiny$\pm$0.09}{-6.9}
& $-$6.64\,\tiny$\pm$0.19
& \relativecell{\textbf{$-$6.77}\,\tiny$\pm$0.11}{-2.0}
& \relativecell{$-$6.71\,\tiny$\pm$0.10}{-1.1}\\

$\downarrow$~Intra-ligand clash frac.\ ($\times10^{-3}$)
& 7.92\,\tiny$\pm$2.26
& \relativecell{2.99$^{*}$\,\tiny$\pm$0.41}{-62.2}
& \relativecell{\textbf{1.53}$^{*}$\,\tiny$\pm$0.10}{-80.7}
& 10.80\,\tiny$\pm$1.21
& \relativecell{8.03\,\tiny$\pm$1.01}{-25.6}
& \relativecell{\textbf{6.13}$^{*}$\,\tiny$\pm$0.32}{-43.2}\\

$\downarrow$~Pocket clash frac.
& .124\,\tiny$\pm$.003
& \relativecell{.102$^{*}$\,\tiny$\pm$.002}{-17.7}
& \relativecell{\textbf{.091}$^{*}$\,\tiny$\pm$.005}{-26.6}
& .282\,\tiny$\pm$.003
& \relativecell{\textbf{.257}$^{*}$\,\tiny$\pm$.006}{-8.9}
& \relativecell{.273$^{*}$\,\tiny$\pm$.003}{-3.2}\\

$\downarrow$~Median strain (kcal/mol)
& 103\,\tiny$\pm$11
& \relativecell{78$^{*}$\,\tiny$\pm$2}{-24.3}
& \relativecell{\textbf{57}$^{*}$\,\tiny$\pm$1}{-44.7}
& 128.7\,\tiny$\pm$9.8
& \relativecell{129.4\,\tiny$\pm$8.2}{+0.5}
& \relativecell{\textbf{121.1}\,\tiny$\pm$0.7}{-5.9}\\

$\downarrow$~Bond-angle JS
& .361\,\tiny$\pm$.006
& \relativecell{.324$^{*}$\,\tiny$\pm$.013}{-10.2}
& \relativecell{\textbf{.268}$^{*}$\,\tiny$\pm$.007}{-25.8}
& .394\,\tiny$\pm$.007
& \relativecell{.396\,\tiny$\pm$.007}{+0.5}
& \relativecell{\textbf{.358}$^{*}$\,\tiny$\pm$.005}{-9.1}\\

$\uparrow$~IFP recovery
& .632\,\tiny$\pm$.007
& \relativecell{.663$^{*}$\,\tiny$\pm$.008}{+4.9}
& \relativecell{\textbf{.700}$^{*}$\,\tiny$\pm$.007}{+10.8}
& .634\,\tiny$\pm$.004
& \relativecell{.680$^{*}$\,\tiny$\pm$.008}{+7.3}
& \relativecell{\textbf{.683}$^{*}$\,\tiny$\pm$.009}{+7.7}\\

$\uparrow$~QED
& .482\,\tiny$\pm$.006
& \relativecell{.502$^{*}$\,\tiny$\pm$.002}{+4.1}
& \relativecell{\textbf{.521}$^{*}$\,\tiny$\pm$.008}{+8.1}
& .436\,\tiny$\pm$.004
& \relativecell{.455\,\tiny$\pm$.021}{+4.4}
& \relativecell{\textbf{.461}$^{*}$\,\tiny$\pm$.010}{+5.7}\\

\bottomrule
\end{tabular}
\end{table}

As reported in Tables~\ref{tab:fm-absolute} and~\ref{tab:absolute},
ESNN-RadTan improves mean performance relative to EGNN across all seven primary metrics in all four settings, with statistically significant improvements replicated across three seeds for 26 of
the 28 setting--metric combinations. Most notably,
intra-ligand clash fractions decrease by
$43.2$--$80.7\%$.

\noindent\textbf{Full-Atom Receptor Conditioning.}
Under diffusion, RadTan reduces intra-ligand clash
fractions from $7.92\times10^{-3}$ to
$1.53\times10^{-3}$ ($80.7\%$) and conformational
strain from 103 to 57\,kcal/mol ($44.7\%$)
relative to EGNN. It also reduces pocket clashes
by $26.6\%$ and bond-angle divergence by $25.8\%$,
while increasing interaction recovery by $10.8\%$
and QED by $8.1\%$.
Both ESNN variants improve all seven
metrics over EGNN across all three seeds
(Table~\ref{tab:perseed}).
These benefits persist under flow matching, where RadTan improves
five of the seven metrics across all three training
seeds against the common EGNN reference.
Intra-ligand clash fractions decrease by $43.2\%$,
pocket clashes by $3.2\%$ and bond-angle divergence
by $9.1\%$, while interaction recovery and QED
increase by $7.7\%$ and $5.7\%$, respectively.

\noindent\textbf{Coarse-Grained Receptor Conditioning.}
Under $C_\alpha$ conditioning, RadTan improves all seven primary metrics over EGNN across all three seeds in both generative formulations. Intra-ligand clash fractions decrease by $74.3\%$
under diffusion and $55.4\%$ under flow matching,
accompanied by reductions in conformational strain
of $43.4\%$ and $24.8\%$, respectively.
Bond-angle divergence decreases by $16.1\%$ and
$10.2\%$, while interaction recovery increases by
$11.3\%$ and $10.8\%$ and QED by $8.2\%$ and
$12.4\%$, respectively.
The strong performance of Identity under full-atom
diffusion highlights the value of the ESNN backbone
itself. Maintaining directional representations
across layers and selectively aggregating neighbouring
features provides a natural inductive bias for
modelling molecular conformation. We next investigate
the additional benefits of learning geometric transport.

\subsection{The Contribution of Learnable Geometric Transport}
\label{sec:transport-results}

We compare ESNN-RadTan and ESNN-Identity to assess
the contribution of learned geometric transport within
the same scalar--vector backbone
(Figure~\ref{fig:decomposition}).

\noindent\textbf{Full-Atom Conditioning.}
\label{sec:fafm}
Under full-atom diffusion, ESNN-RadTan improves all six non-docking metrics over ESNN-Identity(Table~\ref{tab:transport-summary}).
Averaged across seeds, intra-ligand clash fractions
decrease by 49\% and bond-angle divergence by 17\%,
with paired median strain reductions of
16.5--22.9\,kcal/mol.
Under full-atom flow matching, ESNN-RadTan reduces
the reported per-seed median intra-ligand clash
fractions by 19--29\% and bond-angle divergence by
9--10\% relative to ESNN-Identity. 
It also achieves lower median strain and higher
hydrogen-bond counts in all three seeds, although
Identity retains lower pocket clash fractions
(Appendix~\ref{app:fafm}).

\noindent\textbf{Coarse-Grained Conditioning.}
\label{sec:fm-results}
Under $C_\alpha$ flow matching, ESNN-RadTan reduces
mean intra-ligand clash fractions by 28\% and bond-angle
divergence by 12\% relative to ESNN-Identity.
Both metrics, together with interaction recovery and
QED, improve in all three seeds
(Table~\ref{tab:fm-perseed}).
Pocket clashes improve significantly in two seeds.
Paired median strain decreases by approximately
34.5--34.8\,kcal/mol in two seeds but increases by
3.4\,kcal/mol in the remaining seed. These geometric improvements are accompanied by numerically higher PoseBusters all-check pass rates
over requested molecules, rising from $2.12\%$ for
EGNN to $2.76\%$ for Identity and $2.92\%$ for RadTan
(Table~\ref{tab:fm-posebusters}). The improvements persist also with the $C_\alpha$ diffusion approach, where the reported means indicate
63\% fewer intra-ligand clashes and 21\% lower
bond-angle divergence relative to Identity.
RadTan also significantly outperforms EGNN on all
seven primary metrics across all three seeds,
whereas Identity does so on only three.

Taken together, full-atom diffusion and $C_\alpha$ flow
matching provide the clearest evidence for learned
transport. RadTan significantly improves intra-ligand
clashes, bond-angle divergence, interaction recovery
and QED over Identity in all six study--seed comparisons,
and strain and pocket clashes in five.
Docking gains are less consistent, reaching significance
in only one of the six comparisons.
These findings support learned geometric transport as
an inductive bias for molecular generation, showing that
interaction-dependent transformations of directional
features improve molecular geometry beyond the benefits
of maintaining vector-valued representations alone.

\noindent\textbf{Selective Aggregation.}
With identity transport under full-atom
diffusion, attention-based aggregation significantly
improves all seven primary metrics over degree-based
aggregation and EGNN (Figure~\ref{fig:controls}b).
These results highlight the contribution of learned
interaction weighting within the ESNN backbone.

\noindent\textbf{Transport Parameterisation.} Under full-atom diffusion, both Diagonal
and RadTan significantly improve six of the eight
reported evaluation columns over Identity, including
reference-relative Vina in the evaluation.
The gains from spatially isotropic Diagonal transport
suggest that adaptive channel transformations contribute
to performance independently of radial--tangential
anisotropy. Further architectural and transport ablations are
provided in Appendix~\ref{app:ablations}.

\section{Discussion and Conclusion}

We introduced \textsc{Gen-ESNN}, a unified framework
for pocket-conditioned molecular generation through
learnable radial--tangential transport, and established
sufficient conditions for conditional equivariance
under diffusion and flow matching.
Across both generative formulations and receptor
resolutions, ESNN-RadTan reduces intra-ligand clash
fractions by 43--81\% relative to EGNN.
Comparisons with identity transport demonstrate
further improvements in molecular geometry,
interaction recovery and drug-likeness, most
consistently under full-atom diffusion and
$C_\alpha$ flow matching.
These results support interaction-dependent
transformations of directional features as an
effective inductive bias for molecular generation.

\paragraph{Limitations and Future Directions.}
Differences in graph connectivity and hidden widths,
together with architectural ablations,
motivate further controls to distinguish the
contributions of spatial anisotropy, channel
modulation and selective aggregation.
Transport benefits also vary across generative
settings, and improvements in individual geometric
metrics do not establish better overall physical
validity or binding affinity.
Under $C_\alpha$ flow matching, learned transport
introduces a modest sampling overhead relative
to Identity, while both ESNN variants are slower
than EGNN (Table~\ref{tab:fm-cost} in the appendix).
Future work should investigate more efficient
and expressive transport operators, additional
training replicates and standardised evaluation,
including corrected diffusion validity and interaction
analyses and independent validation on an untouched
partition.

Our findings motivate geometric transport as a
design principle for equivariant generative models,
connecting symmetry-preserving representations
with adaptive information exchange between
interacting atoms.

\clearpage
\bibliographystyle{plainnat}
\bibliography{references}
\clearpage
\appendix
% Appendix styling adapted from the supplied preamble_appendix(2).tex,
% using the same breakable tcolorbox left bars as the main manuscript.
% This is loaded AFTER \begin{document}; packages are loaded in main.tex.

% Supplementary table accents, symbols and colors.
\providecolor{Green}{RGB}{0,128,0}
\providecolor{Red}{RGB}{200,0,0}
\providecommand{\cmark}{\textcolor{Green}{\ding{51}}}
\providecommand{\xmark}{\textcolor{Red}{\ding{55}}}
\providecolor{Top1}{HTML}{0072B2}
\providecolor{Top2}{HTML}{E69F00}
\providecolor{Top3}{HTML}{CC79A7}
\providecolor{ufill}{HTML}{E1D5E7}
\providecolor{uborder}{HTML}{9673A6}
\providecolor{vfill}{HTML}{D5E8D4}
\providecolor{vborder}{HTML}{82B366}
\sisetup{mode=text,table-alignment-mode=none,reset-text-family=false,
  reset-text-series=false,reset-text-shape=false,table-number-alignment=center,
  table-align-comparator=false,table-align-text-pre=false,
  table-align-text-post=false,round-mode=uncertainty,round-precision=3}

% Do not wrap theorem/proof again: theorem_bars.tex already styles them.
% Restatements keep the original theorem number and use exactly the same
% colored left-bar design, without creating a new theorem counter entry.
% Syntax: \begin{restatedtheorem}[Optional title]{label} ... \end{restatedtheorem}
\newenvironment{restatedtheorem}[2][]{%
  \begin{tcolorbox}[mybarstyle=theorembar]%
  \noindent\textbf{Theorem~\ref{#2}}%
  \if\relax\detokenize{#1}\relax\textbf{.}%
  \else\textbf{ (#1).}\fi\enspace\itshape\ignorespaces
}{\end{tcolorbox}}
\newenvironment{restatedproposition}[2][]{%
  \begin{tcolorbox}[mybarstyle=propositionbar]%
  \noindent\textbf{Proposition~\ref{#2}}%
  \if\relax\detokenize{#1}\relax\textbf{.}%
  \else\textbf{ (#1).}\fi\enspace\itshape\ignorespaces
}{\end{tcolorbox}}
\newenvironment{restatedlemma}[2][]{%
  \begin{tcolorbox}[mybarstyle=lemmabar]%
  \noindent\textbf{Lemma~\ref{#2}}%
  \if\relax\detokenize{#1}\relax\textbf{.}%
  \else\textbf{ (#1).}\fi\enspace\itshape\ignorespaces
}{\end{tcolorbox}}
\newenvironment{restatedcorollary}[2][]{%
  \begin{tcolorbox}[mybarstyle=corollarybar]%
  \noindent\textbf{Corollary~\ref{#2}}%
  \if\relax\detokenize{#1}\relax\textbf{.}%
  \else\textbf{ (#1).}\fi\enspace\itshape\ignorespaces
}{\end{tcolorbox}}

% Names used by hyperref's \autoref.
\providecommand*{\theoremautorefname}{Theorem}
\providecommand*{\lemmaautorefname}{Lemma}
\providecommand*{\propositionautorefname}{Proposition}
\providecommand*{\definitionautorefname}{Definition}
\providecommand*{\corollaryautorefname}{Corollary}
\providecommand*{\remarkautorefname}{Remark}
\providecommand*{\assumptionautorefname}{Assumption}

\begin{center}
    {\LARGE\bfseries Sheaf-Based Geometric Transport for Structure-Based Drug Design\par}
    \vspace{0.4em}
    {\Large Supplementary Material\par}
\end{center}

\vspace{1em}
\phantomsection
\addcontentsline{toc}{part}{Supplementary Material}
\etocsetnexttocdepth{3}
\vspace{-0.65cm}
\begingroup
\small
\localtableofcontents
\endgroup
\vspace{1em}

\FloatBarrier
\section{Extended Related Work}\label{app:related}

We expand Section~\ref{sec:related} with further context
on molecular generation, equivariant representations,
learnable sheaf transport and molecular evaluation.

\subsection{Structure-Based Molecular Generation}

Autoregressive models, such as Pocket2Mol and ResGen,
sequentially construct ligands conditioned on the receptor
environment and the partially generated molecule
\citep{peng2022pocket2mol,resgen2023}.
Building on denoising diffusion probabilistic models
\citep{ho2020ddpm} and equivariant diffusion for
three-dimensional molecular generation
\citep{hoogeboom2022equivariant}, DiffSBDD and TargetDiff
jointly model ligand coordinates and atom features
under protein pocket conditioning
\citep{schneuing2024diffsbdd,guan2023targetdiff}.
MolCRAFT introduces a complementary formulation based
on Bayesian flow networks, addressing the coexistence
of continuous coordinates and discrete atom identities
through a unified continuous parameter space
\citep{qu2024molcraft}.

Flow matching, rectified flows and stochastic
interpolants provide frameworks for learning continuous
generative dynamics
\citep{lipman2023flowmatching,liu2023rectified,albergo2023interpolants},
with the choice of endpoint coupling influencing
the resulting probability paths \citep{tong2024cfm}.
Equivariant Flow Matching introduces symmetry-preserving
probability transport for three-dimensional molecular
structures \citep{song2023equifm}, while SemlaFlow combines
equivariant flow matching with latent attention and
scalar--vector representations \citep{irwin2025semlaflow}.
FLOWR extends this approach to structure-aware
ligand generation under multiple forms of molecular
conditioning \citep{cremer2026flowr}.

\subsection{Equivariant Geometric Learning}

EGNNs propagate geometric information by jointly
updating invariant node features and equivariant coordinates
through relative-displacement-based interactions
\citep{satorras2021egnn}.
Scalar--vector architectures, including PaiNN
and Geometric Vector Perceptrons (GVPs), additionally
maintain explicit directional hidden representations,
enabling interactions between invariant and covariant
feature channels \citep{schutt2021painn,jing2021gvp}.
Other architectures, such as Tensor Field
Networks and SE(3)-Transformers, employ higher-order
representations and equivariant interaction kernels
\citep{thomas2018tensor,fuchs2020se3}.

The use of directional representations is
therefore well established in geometric deep learning,
including molecular generative architectures such as
SemlaFlow and FLOWR
\citep{irwin2025semlaflow,cremer2026flowr}.
ESNNs introduce explicit, edge-dependent
transport operators that transform these representations
before neighbourhood aggregation
\citep{borgi2026esnn}.

\subsection{Sheaf Neural Networks and Geometric Transport}

\noindent\textbf{Learnable Sheaf Geometry.}
Cellular sheaves extend graph-based representations
by associating local vector spaces with graph elements
and restriction maps with their incidence relations
\citep{hansen2020sheaf}.
Neural Sheaf Diffusion (NSD) introduces learnable
restriction maps into graph diffusion, connecting
the resulting sheaf geometry to heterophily and
oversmoothing \citep{bodnar2022neural}.
Connection-Laplacian constructions further
incorporate geometric information through orthogonal
alignments between local tangent spaces
\citep{barbero2022connection}. Further neural sheaf diffusion extensions then exploit heterogeneous graphs, hypergraphs and long-range interactions \citep{braithwaite2026hetsheaf, duta2025sheafhypergraphnetworks, borgi2025polynsd, vanlooy2026onda}.

\noindent\textbf{Sheaf-Based Attention and Message Passing.}
Sheaf Attention Networks connect attention-based
aggregation with matrix-valued interaction operators
\citep{barbero2022attention}.
Topological Attention (Top-A) introduces
edge-dependent transformations between attention heads
before neighbourhood aggregation
\citep{ali2026heads}.
Sheaf-MPNN provides a unified message-passing
framework for sheaf neural architectures, expressing
sheaf propagation through local incidence-wise
transformations and aggregation
\citep{borgi2026sheafmpnn}.
These approaches distinguish the weighting
of interactions from the transformation of the
information being propagated.

\noindent\textbf{Equivariant Geometric Transport.}
ESNN extends sheaf-based learning to geometric
representations by parameterising directed transport
operators that respect Euclidean transformation laws
\citep{borgi2026esnn}.
The effectiveness of this mechanism has been
investigated in particle dynamics, mesh-based
simulation, point-cloud classification and molecular
property prediction \citep{borgi2026esnn}.
\textsc{Gen-ESNN} extends this approach
to conditional molecular generation. Here, equivariance
concerns simultaneous rigid transformations of the
receptor--ligand system, as distinct from independent
changes of basis in individual sheaf stalks.

\noindent\textbf{The Role of Learned Transport.}
\citet{hernandez2026necessity} show that
identity-restriction configurations can achieve competitive
performance on several heterophilic graph-learning tasks.
\citet{fiorini2026benchmarking} examine sheaf architectures
in inductive settings, highlighting the role of transport
parameterisations and architectural choices. These studies
motivate our comparison between learned and identity
transport within a common geometric backbone.

\subsection{Evaluating Molecular Generation}

Docking scores provide a computational estimate
of protein--ligand compatibility
\citep{trott2010vina},
but do not fully characterise molecular geometry
or experimental binding affinity.
PoseCheck examines steric clashes, molecular strain
and protein--ligand interactions, identifying
geometric deficiencies that may be obscured by
subsequent docking or structural optimisation
\citep{harris2023posecheck}.
PoseBusters introduces explicit chemical and physical
validity checks for generated molecular poses
\citep{buttenschoen2024posebusters}.
GenBench3D further demonstrates the importance of
ligand conformational quality, showing that structural
relaxation can improve geometric validity without
necessarily improving docking scores
\citep{baillif2024genbench3d}.

These observations motivate the separate
assessment of generated molecular geometry, docking
performance and physical validity in
Section~\ref{sec:experiments}.

\FloatBarrier
\section{Theoretical Foundations and Architectural Details}
\label{app:model}

We provide the transport characterisation, equivariance
proofs and architectural details supporting
Section~\ref{sec:method}.

\subsection{Characterisation of Radial--Tangential Transport}
\label{app:transport-proof}

We recall the characterisation of
displacement-conditioned linear vector maps underlying
the RadTan transport operator in Eq.~\eqref{eq:transport}
\citep{borgi2026esnn}.

\begin{proposition}[Radial--tangential characterisation]
\label{prop:radial-tangential}
Let $c$ be a fixed invariant context and let
$A(r,c):\R^3\to\R^3$ be a family of linear maps for
$r\neq 0$,
where $r$ is the only covariant conditioning input.
Then:
\[
 A(Qr,c)=QA(r,c)Q^\top
 \quad \text{for all } Q\in\OO(3)
\]
if and only if:
\[
 A(r,c)=\alpha(\|r\|,c)P^\parallel(r)
       +\beta(\|r\|,c)P^\perp(r),
\]
where $P^\parallel$ and $P^\perp$ are the projectors
defined in Eq.~\eqref{eq:projectors}, and $\alpha,\beta$
are scalar functions.
\end{proposition}

\begin{proof}
Set $\rho=\|r\|$ and choose coordinates with $r=\rho e_1$.
The stabiliser of $r$ in $\OO(3)$ is
\[
 H_r=\{\operatorname{diag}(1,R):R\in\OO(2)\}.
\]
Equivariance requires $A$ to commute with every element of
$H_r$. Relative to $\R^3=\operatorname{span}(e_1)
\oplus e_1^\perp$, write
\[
 A=\begin{pmatrix}a&b^\top\\d&B\end{pmatrix}.
\]
Commutation with $\operatorname{diag}(1,-I_2)$ gives
$b=d=0$. Commutation with planar rotations restricts
$B$ to $\beta I_2+\gamma J$, where
$J=\left(\begin{smallmatrix}0&-1\\1&0\end{smallmatrix}\right)$.
A planar reflection forces $\gamma=0$. Thus
$A=\operatorname{diag}(a,\beta,\beta)$ in the aligned
frame. Since $\OO(3)$ acts transitively on each sphere
of radius $\rho$, the coefficients depend only on
$\rho$ and $c$. Transforming back gives the stated
form with $\alpha=a$. The converse follows from
Eq.~\eqref{eq:projector-equivariance}.
\end{proof}

\begin{figure}[htbp]
\centering
\includegraphics[width=\linewidth]{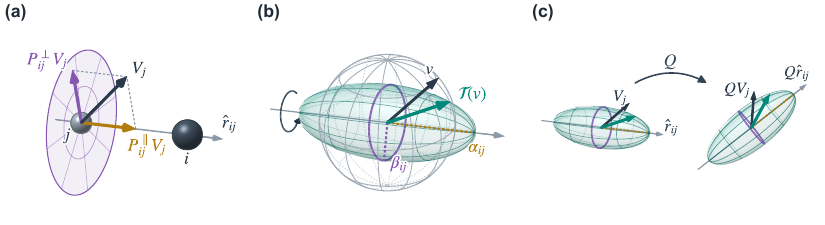}\par
\panelsubcaption{0.29\linewidth}{Radial--tangential decomposition.}\hfill
\panelsubcaption{0.32\linewidth}{Geometric action of transport.}\hfill
\panelsubcaption{0.34\linewidth}{Rotation equivariance.}
\caption{\textbf{Geometric Interpretation of Radial--Tangential Transport.}
\textbf{(a)} Vector decomposition parallel and
perpendicular to the interatomic axis.
\textbf{(b)} For a fixed interaction context and nonzero
coefficients, single-channel transport maps the unit sphere
to a spheroidal surface with axial and equatorial radii
$|\alpha_{ij}|$ and $|\beta_{ij}|$, respectively.
\textbf{(c)} Simultaneous rotation of the axis and input
vector induces the same rotation of the transported vector.}
\label{fig:transport-geometry}
\end{figure}

Applying the characterisation to each
input--output channel pair yields the multi-channel form
in Eq.~\eqref{eq:transport}. The factorisation in
Eq.~\eqref{eq:transport-parameterisation} restricts the
invariant channel maps to a learned mixing matrix
followed by context-dependent channel scaling.
Figure~\ref{fig:transport-geometry} illustrates the
single-channel action.
Under $\SO(3)$, the stabiliser is instead $\SO(2)$ and
the skew term is admissible. The single-channel map may
additionally contain $\gamma(\|r\|,c)[\hat r]_\times$,
where $[\hat r]_\times v=\hat r\times v$.
Further covariant conditioning inputs can also admit
additional spatial operators.

At $r=0$, an isotropic channel map
$\mathcal T_0(V)=VM_0(c)$ preserves equivariance under
the same assumptions. Regularising the direction with
$r/(\|r\|+\varepsilon)$ also preserves covariance,
although the resulting outer product is not an exact
orthogonal projector.

\subsection{Conditional Generative Equivariance}
\label{app:proof}

We next show how equivariant transport and molecular
updates yield a conditional generative distribution
that respects the symmetries of the receptor--ligand
system.

\noindent\textbf{Coordinate Centring.}
Let $g=(Q,\tau)$ act simultaneously on the
ligand and pocket, and choose a covariant origin
$o(g\pocket)=Qo(\pocket)+\tau$, such as the pocket centroid.
In the common centred frame, ligand and receptor coordinates
transform as
$\bar x_i^{\,g}=Q\bar x_i$ and
$\bar p_j^{\,g}=Q\bar p_j$.
Thus the induced action on the centred ligand state
$z=(X,H)$ is $R_Qz=(XQ^\top,H)$, where coordinates are
stored as rows. For fixed ligand size, isotropic coordinate
noise is compatible with this action, including on a
centre-of-mass projected subspace when the projection
commutes with the group action. The joint conditional
base law must satisfy
$\mu^{g\pocket}=(R_Q)_\#\mu^\pocket$,
where $(R_Q)_\#$ denotes pushforward.
Restoring the origin recovers the affine action $g$
on physical coordinates.

\noindent\textbf{Network Equivariance.}
Distance-based graph construction and
invariant attention logits preserve neighbourhoods and
aggregation weights. By Eq.~\eqref{eq:transport-equivariance},
the aggregation in Eq.~\eqref{eq:aggregation} transforms
as $\widetilde V_i^{\,g}=Q\widetilde V_i$.
Channel-wise vector mixing, invariant contractions,
norm-based nonlinearities and the coordinate update in
Eq.~\eqref{eq:kinematic} preserve the node transformation
laws in Eq.~\eqref{eq:node-action}. Fixing the receptor
coordinates also commutes with the group action.
With symmetry-compatible initialisation, normalisation
and readout, composition of the layers yields an
equivariant noise predictor or velocity field.

\subsubsection{Equivariance of Diffusion and Flow Matching}
\label{app:fmproof}
With the centred group action and network transformation
laws established, we now state sufficient conditions
for both sampling procedures to preserve conditional
equivariance.

\begin{proposition}[Conditional generative equivariance]
\label{prop:conditional-equivariance}
Let $G=\EE(3)$ or $\mathrm{SE}(3)$, and suppose that
$p(N_L\mid g\pocket)=p(N_L\mid\pocket)$ for all $g\in G$.
For each ligand size, assume a symmetry-compatible
common centring convention and an equivariant conditional
base law. Assume that the respective noise predictor or
velocity field is equivariant under $R_Q$. For diffusion,
assume that the reverse Gaussian mean is formed from the
centred state and predicted noise with invariant schedule
coefficients, and that its covariance transforms as
$\Sigma_t^{g\pocket}(R_Q z)
=R_Q\Sigma_t^\pocket(z)R_Q^\top$, with $R_Q$ acting
on the vectorised state. For flow matching, assume
a fixed Euler time grid shared by transformed pockets.
Then the respective samplers induce equivariant conditional
distributions of generated typed coordinates, provided
that any additional sampling operations, coordinate
reconstruction and atom-type discretisation commute
with the corresponding group actions.
\end{proposition}

\begin{proof}
Fix the ligand size and denote the conditional distribution
of the centred state by $\mu_t^\pocket$.

\noindent\emph{Diffusion.}
Let $K_t^\pocket$ be the reverse transition kernel from
$t$ to $t-1$. Equivariance of the noise predictor and
the covariance assumption imply that the reverse Gaussian
mean and covariance transform under $R_Q$ as required,
hence, for every measurable state event $B$, we have: 
\[
 K_t^{g\pocket}(R_Q B\mid R_Qz)
 =K_t^\pocket(B\mid z).
\]
If $\mu_t^{g\pocket}=(R_Q)_\#\mu_t^\pocket$, then: 
\begin{align*}
 \mu_{t-1}^{g\pocket}(R_Q B)
 &=\int K_t^{g\pocket}(R_Q B\mid R_Qz)\,
          \mu_t^\pocket(dz)\\
 &=\int K_t^\pocket(B\mid z)\,\mu_t^\pocket(dz)\\
 &=\mu_{t-1}^\pocket(B).
\end{align*}
The equivariant base law at $t=T$ gives the induction
hypothesis, which therefore holds at $t=0$.

\noindent\emph{Flow matching.}
The Euler update on the centred state is
$F_k^\pocket(z)=z+h_k\vv_\theta(z,\pocket,t_k)$.
By linearity of $R_Q$ and equivariance of the velocity
field, we have: 
\[
 F_k^{g\pocket}(R_Qz)=R_Q F_k^\pocket(z).
\]
Composition over the fixed time grid preserves this
identity, and pushforward of the equivariant initial
law yields an equivariant terminal distribution.

In both cases, restoring the common coordinate frame
and discretising the atom features preserve the symmetry.
Mixing over the invariant atom-count law then gives
Eq.~\eqref{eq:conditional-equivariance}.
\end{proof}

For the continuous-time flow in
Eq.~\eqref{eq:fm-ode}, the same conclusion holds if
the ODE admits a unique solution on $[0,1]$ for almost
every initial state under the conditional base law.
Indeed, equivariance of the velocity field and uniqueness
give $\phi_t^{g\pocket}\circ R_Q=R_Q\circ\phi_t^\pocket$,
where $\phi_t^\pocket$ is the solution map.
The discrete Euler result does not require this
continuous-time regularity assumption.

The full-atom interaction context includes
a reflection-odd pseudoscalar. The proposition therefore
applies with $G=\mathrm{SE}(3)$ in the full-atom setting
and $G=\EE(3)$ in the reflection-equivariant setting,
subject to the stated assumptions. These guarantees extend
to reconstructed molecular graphs when bond reconstruction
and subsequent processing commute with the same group
action.

\FloatBarrier

\subsection{Architectural Details}
\label{app:implementation}
We now describe how these constructions are implemented
through molecular representations, interaction graphs
and transport-based layer updates.

\subsubsection{Geometric Representations and Interaction Graphs}
On this interaction graph, each layer combines
transported features and refines ligand coordinates
while retaining the fixed receptor context. We begin with the node representations and graph
construction that supply the geometric context
for each interaction. In the scalar--vector representation of
Eq.~\eqref{eq:stalk}, we set $c_s=C$ and $c_v=mC$,
where $C$ is the scalar feature width and $m$ the number
of vector feature groups. Scalar features are initialised
from molecular attribute embeddings and time conditioning.
Vector features, when not available as inputs, are
initialised from centred geometric quantities through
channel-wise transformations. In addition to the geometric
contractions described in Section~\ref{sec:radial-tangential},
the interaction context includes radial-basis distance
embeddings and interaction-type embeddings.

\begin{figure}[t]
\centering
\begin{minipage}[c]{0.69\linewidth}
\includegraphics[width=\linewidth,trim=0 0 0 26,clip]
{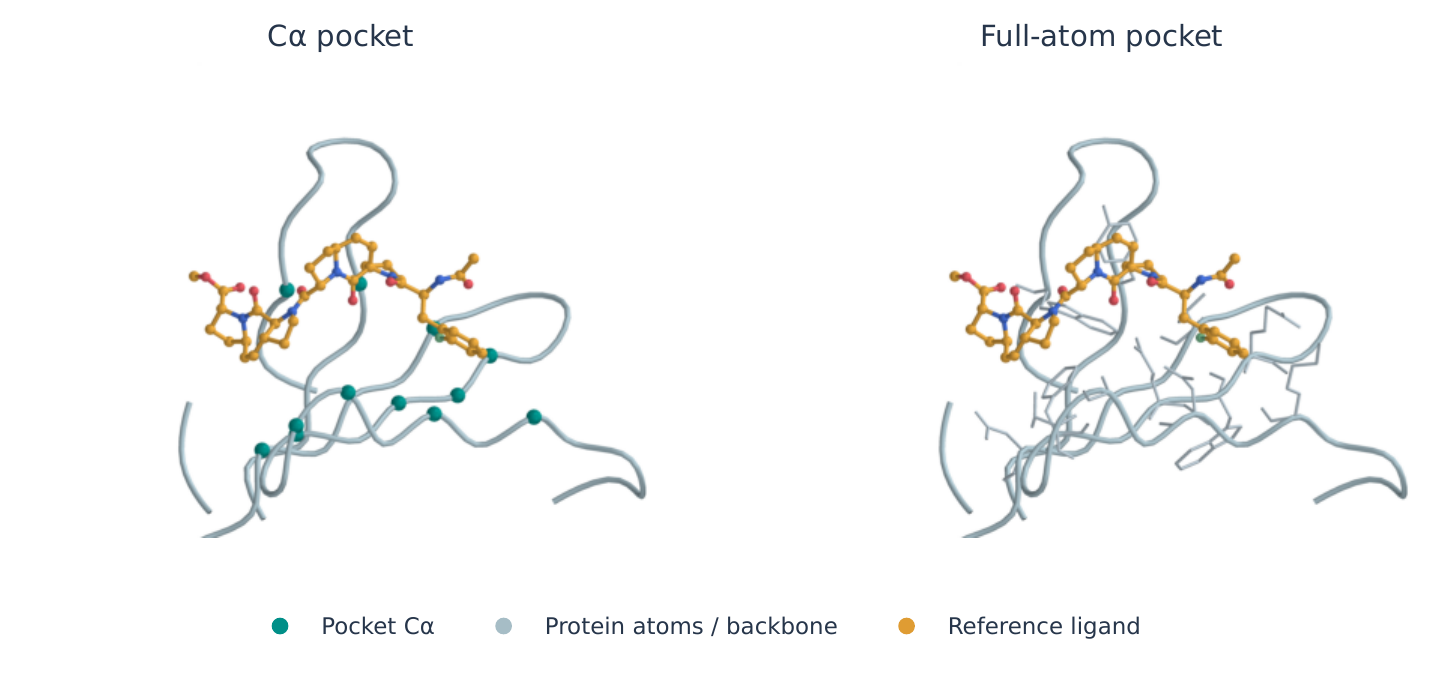}\par
\panelsubcaption{0.47\linewidth}{$C_\alpha$ Receptor.}\hfill
\panelsubcaption{0.47\linewidth}{Full-atom Receptor.}
\end{minipage}\hfill
\begin{minipage}[c]{0.31\linewidth}
\caption{\textbf{Receptor Conditioning at Different
Geometric Resolutions.}
Coarse-grained $C_\alpha$ and full-atom
representations of the same protein--ligand complex
(5NDU--8V2), with pocket residues selected within
5\,\AA{} of the reference ligand for visualisation.}
\label{fig:receptor-representations}
\end{minipage}
\end{figure}

Graph connectivity is determined at the
beginning of each network evaluation, with edge geometry
recomputed at each layer. The interaction cutoffs and
model-specific configuration details are given in
Appendix~\ref{app:protocol}. The two receptor resolutions
are illustrated in Figure~\ref{fig:receptor-representations}.

\subsubsection{Geometric Message Passing and Coordinate Updates}

\begin{figure}[t]
\centering
\includegraphics[width=\linewidth]{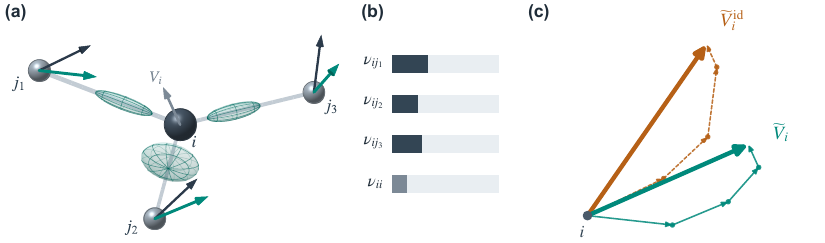}\par
\panelsubcaption{0.42\linewidth}{Edge-dependent transport.}\hfill
\panelsubcaption{0.17\linewidth}{Attention weights.}\hfill
\panelsubcaption{0.35\linewidth}{Geometric aggregation.}
\caption{\textbf{Geometric Transport and Attention-Weighted Aggregation.}
\textbf{(a)} Edge-dependent transformations
of neighbouring vector representations.
\textbf{(b)} Receiver-normalised attention over
$\mathcal N(i)\cup\{i\}$.
\textbf{(c)} Learned (teal) and identity (orange)
transport produce different aggregated vectors from
identical inputs and attention weights.}
\label{fig:layer}
\end{figure}

Transport and aggregation follow
Eqs.~\eqref{eq:transport} and~\eqref{eq:aggregation}
within each attention head. Figure~\ref{fig:layer}
illustrates how learned transport changes the aggregated
vector representation even for fixed attention weights.

The full-atom ESNN diffusion configurations
use two vector feature groups, four attention heads and
16 radial-basis features, together with stalk normalisation,
residual vector gating, vector-to-scalar communication and
coordinate-input normalisation. Coordinate refinement
follows Eq.~\eqref{eq:kinematic}, with the displacement
bound $b=4$\,\AA{} unless otherwise specified.

\subsubsection{Transport Parameterisations and Architectural Controls}
Finally, we describe the transport variants and
aggregation controls used to examine the contributions
of individual architectural components. Table~\ref{tab:transport-definitions}
summarises the transport parameterisations evaluated in
the full-atom diffusion ablations. In the degree-based
aggregation control, neighbourhood-normalised attention
is replaced by degree-based weighting. A further control
removes vector features under degree-based aggregation.
Hidden widths are adjusted to maintain comparable
parameter counts (Appendix~\ref{app:ablations}).
Bundle denotes the orthogonal transport variant used
in our DiffSBDD adaptation.

\begin{table}[htbp]
\centering
\small
\setlength{\tabcolsep}{4pt}
\renewcommand{\arraystretch}{1.12}
\caption{\textbf{Geometric Transport Families.}
Transport parameterisations evaluated under full-atom diffusion.}
\label{tab:transport-definitions}
\begin{tabularx}{\linewidth}{@{}p{0.20\linewidth}>{\raggedright\arraybackslash}X@{}}
\toprule
\textbf{Transport} & \textbf{Geometric action}\\
\midrule
Identity & Passes neighbouring vectors without learned edge-dependent transformations.\\
Diagonal & Spatially isotropic modulation with learnable channel transformations and context-dependent gates.\\
Bundle & Feature-conditioned orthogonal spatial action with channel transformations and gates.\\
Unified & Identity, radial, tangential and feature-derived skew components.\\
RadTan & Separate radial and tangential projections with learnable channel transformations and gates.\\
\bottomrule
\end{tabularx}
\end{table}

\FloatBarrier
\section{Experimental Details and Additional Results}
\label{app:experiments}

We expand on Section~\ref{sec:experiments} by describing how the four studies were conducted and examining which effects of transport recur across seeds.

\subsection{Datasets, Training and Sampling}
\label{app:protocol}

The four studies draw on Binding MOAD and differ in how they represent the receptor and generate ligands.

\noindent\textbf{Dataset.}
The Binding MOAD 2020 dataset comprises $43{,}724$ filtered examples from
$23{,}438$ PDB entries and $1{,}413$ EC classes.
This is the filtered dataset size, not the
size of the experimental partition. The family-disjoint
partition in Section~\ref{sec:experiments} excludes two
degenerate pockets from the nominal test split. Evaluation
may use the full receptor even when generation is conditioned
on $C_\alpha$ coordinates.

\noindent\textbf{Full-Atom Conditioning.}
We begin with the two studies that represent the receptor at atomic resolution.
The full-atom diffusion and flow-matching studies
use the configurations in Table~\ref{tab:fa-configurations}.
The ESNN diffusion architecture is described in
Appendix~\ref{app:implementation}. All configurations have a
nominal training budget of 200 epochs, batch size 8 and learning
rate $2.5\times10^{-4}$, without early stopping. One RadTan
diffusion run is reported to have completed 199 epochs. Flow matching uses FP32
training and $905{,}800$ optimisation steps per run. The parameters of the five best
validation checkpoints are averaged for generation, using 500
reverse diffusion steps or 500 Euler steps, respectively. Each
study targets 50 ligands per pocket.

\begin{table}[htbp]
\centering
\small
\setlength{\tabcolsep}{4pt}
\renewcommand{\arraystretch}{1.12}
\caption{\textbf{Full-Atom Architectural Configurations.}
Architectural configurations shared by the
full-atom diffusion and flow-matching studies. Parameter
counts are reported for flow matching.}
\label{tab:fa-configurations}
\begin{tabularx}{\linewidth}{@{}p{0.34\linewidth}*{3}{>{\centering\arraybackslash}X}@{}}
\toprule
\textbf{Component} & \textbf{EGNN} & \textbf{ESNN-Identity} & \textbf{ESNN-RadTan}\\
\midrule
Hidden width & 242 & 126 & 104\\
Layers & 5 & 6 & 6\\
Trainable parameters & 3{,}637{,}682 & 3{,}668{,}341 & 3{,}631{,}471\\
Ligand connectivity & Dense & 8\,\AA{} radius & 8\,\AA{} radius\\
Receptor cutoff (\AA{}) & 4 & 4 & 4\\
Ligand--receptor cutoff (\AA{}) & 7 & 7 & 7\\
\bottomrule
\end{tabularx}
\end{table}

\phantomsection
\label{app:fm-protocol}
\noindent\textbf{Coarse-Grained Flow Matching.}
For flow matching, we also consider a coarser representation in which each residue is represented by its $C_\alpha$ atom.
The coarse-grained flow-matching study uses
$36{,}228$ training examples and the configurations in
Table~\ref{tab:fm-arms}. All models are trained for 200 epochs
($113{,}400$ optimisation steps), with batch size 64 and learning
rate $2\times10^{-3}$, without early stopping or exponential
moving averaging. We average the five best validation
checkpoints and use 250 Euler steps with $\sigma_{\min}=0$.
The evaluation comprises 50 retained ligands per pocket for
each of the 1{,}498 pockets.

\begin{table}[htbp]
\centering
\small
\setlength{\tabcolsep}{5pt}
\renewcommand{\arraystretch}{1.15}
\caption{\textbf{Architectural Configurations under $C_\alpha$ Flow Matching.}
The three models have parameter counts within $1.1\%$ of one another.}
\label{tab:fm-arms}

\begin{tabularx}{\linewidth}{
    @{}
    >{\raggedright\arraybackslash}p{0.25\linewidth}
    *{3}{>{\raggedright\arraybackslash}X}
    @{}
}
\toprule
\textbf{Component}
& \textbf{EGNN}
& \textbf{ESNN-Identity}
& \textbf{ESNN-RadTan}\\
\midrule

Hidden width
& 128
& 72
& 60\\

Message-passing layers
& 5
& 5
& 5\\

Trainable parameters
& 1{,}007{,}948
& 1{,}011{,}593
& 1{,}018{,}925\\

Vector feature groups
& --
& 2
& 2\\

Geometric transport
& --
& Identity
& Learnable radial--tangential\\

Interaction weighting
& Sigmoid edge gating
& 4-head neighbourhood attention
& 4-head neighbourhood attention\\

Ligand connectivity
& Fully connected
& 8\,\AA{} radius
& 8\,\AA{} radius\\

\bottomrule
\end{tabularx}
\end{table}

\phantomsection
\label{app:ca-protocol}
\noindent\textbf{Coarse-Grained Diffusion.}
We use the same $C_\alpha$ representation to study diffusion.
The diffusion study uses coordinate-input
normalisation and displacement bound $b=4$\,\AA{} for the ESNN
variants and a retrained EGNN of width 133. The remaining
training and sampling hyperparameters are unavailable.

\noindent\textbf{Sampling and Evaluation Cohorts.}
For flow matching, the endpoints of
Eq.~\eqref{eq:fm-path} are independently sampled conditional
on the receptor pocket and ligand size, with coordinate noise
on the configured zero-centre-of-mass subspace. In the full-atom
flow-matching study, sampling is unseeded, as in full-atom diffusion.
Both flow-matching studies use a 130-pocket docking and PoseBusters
subset. For $C_\alpha$ flow matching, strain, interaction fingerprints
and PoseBusters are evaluated using the first 20 accepted ligands
per pocket under the respective evaluation protocols. Full-atom
flow matching generates 50 ligands per pocket across 1{,}498 pockets.

\noindent\textbf{Molecular Reconstruction.}
Ligand sizes are sampled before generation,
and generated coordinates are restored to the receptor frame.
Atom features are discretised and bonds reconstructed from the
resulting typed coordinates. Under $C_\alpha$ flow matching,
the primary evaluation uses 50 retained molecules per pocket,
which need not correspond to 50 generation attempts.

\FloatBarrier
\subsection{Evaluation Metrics and Statistical Analysis}
\label{app:perseed}

Because the number of evaluated ligands varies across protocols, we specify how each metric summarises the molecules generated for a given pocket.
Table~\ref{tab:metrics} defines the seven primary
metrics. Reference-relative Vina is retained in the statistical
families in which it was evaluated. The pocket-level contrast in
Eq.~\eqref{eq:paired-effect} is the median of paired differences
on the common finite evaluation set for each metric and model pair.

\begin{table}[htbp]
\centering
\small
\setlength{\tabcolsep}{4pt}
\renewcommand{\arraystretch}{1.12}
\caption{\textbf{Molecular Evaluation Metrics.} Arrows denote metrics to be minimised ($\downarrow$) or maximised ($\uparrow$). Docking and strain are measured in kcal/mol; fractions and divergences are dimensionless.}
\label{tab:metrics}
\begin{tabularx}{\linewidth}{@{}p{0.29\linewidth}>{\raggedright\arraybackslash}X@{}}
\toprule
\textbf{Metric} & \textbf{Definition}\\
\midrule
Vina $\downarrow$ & Best evaluated AutoDock Vina score per pocket; under $C_\alpha$ flow matching, the primary score follows local optimisation.\\
Intra-ligand clash $\downarrow$ & Fraction of eligible nonbonded ligand atom pairs below the van der Waals distance threshold.\\
Pocket clash $\downarrow$ & Fraction measuring ligand--receptor steric conflicts.\\
Median strain $\downarrow$ & Per-pocket median energy difference between generated and locally relaxed ligand conformations (MMFF with UFF fallback).\\
Bond-angle JS $\downarrow$ & Jensen--Shannon divergence between generated and reference bond-angle distributions.\\
IFP recovery $\uparrow$ & Fraction of reference protein--ligand interactions recovered, using ProLIF.\\
QED $\uparrow$ & Mean Quantitative Estimation of Drug-likeness (QED) over evaluated molecules within each pocket.\\
\multicolumn{2}{@{}l}{\textit{Additional docking quantity}}\\
Reference-relative Vina $\downarrow$ & Vina score minus the reference-ligand score for the same pocket.\\
\bottomrule
\end{tabularx}
\end{table}

\noindent\textbf{Statistical Comparisons.}
We apply paired Wilcoxon signed-rank tests with
Holm correction separately within each experimental comparison
family. The median paired difference is a descriptive effect size,
distinct from the signed-rank test statistic. The full-atom diffusion families contain nine models
for the main ablations and three for each replication family.
For $C_\alpha$ flow matching, two-sided tests are corrected over
24 comparisons per seed and cohort (eight evaluation columns
and three contrasts). For full-atom flow matching, the complete
architectural and ESNN-only families contain 256 and 160 comparisons,
respectively. The nominal significance threshold, exact full-atom
diffusion test counts and treatment of zero differences and ties
are not documented in the available summaries.

In $C_\alpha$ flow matching, finite paired support
comprises 129 pockets for docking, 1{,}448 for bond-angle divergence,
1{,}315 for IFP recovery, 1{,}495--1{,}498 for strain and 1{,}498
for clash fractions and QED. Full-atom diffusion docking comprises
approximately 1{,}475--1{,}477 paired pockets.

B, W and NS denote significant improvement,
significant deterioration and non-significance, respectively;
NR denotes an unreported quantity. Counts over eight evaluation
columns in the diffusion and $C_\alpha$ flow-matching studies include
reference-relative Vina, which is not an independent endpoint.
The full-atom flow-matching counts against the common EGNN
reference are consistent with the seven primary metrics plus
reference-relative Vina, but the eighth column cannot be
confirmed from the original statistical outputs. Seed-wise
tests are not pooled; reported sample standard deviations describe
variation across trained models.

\noindent\textbf{Architectural Contrasts.}
\label{app:estimands}
All contrasts are evaluated directly because
medians of paired differences are not generally additive.

\noindent\textbf{Relative Performance.}
\label{app:relative}
Relative changes in Tables~\ref{tab:fm-absolute}
and~\ref{tab:absolute} are defined as
$100(\bar m_M-\bar m_R)/|\bar m_R|$, where $\bar m_M$ and
$\bar m_R$ are the model and EGNN means across seeds within
the same experimental setting. These ratios are descriptive
and distinct from the paired effects. The full-atom flow-matching
significance markers in Table~\ref{tab:absolute} use the common
EGNN reference specified in Table~\ref{tab:fafm-perseed}.
Aggregate comparisons across reference runs are reported separately
in Table~\ref{tab:fafm-transport-counts}; they do not establish
metric-wise replication across every reference.

\FloatBarrier
\subsection{Extended Molecular Generation Results}

We examine diffusion and flow matching in turn, using the results for individual seeds to assess the consistency of the architectural contrasts.

\noindent\textbf{Full-Atom Diffusion.}
Under full-atom diffusion, docking and the remaining metrics show different patterns across seeds.
Table~\ref{tab:perseed} reports the three seed-matched
architectural contrasts. RadTan improves all six non-docking metrics
relative to Identity at all three seeds; docking outcomes vary across
seeds.

\begin{table}[htbp]
\centering
\footnotesize
\setlength{\tabcolsep}{4pt}
\renewcommand{\arraystretch}{1.12}
\caption{\textbf{Seed-Wise Paired Comparisons under Full-Atom Diffusion.}
Median paired differences using seed-matched references.
All effects are Holm-significant and favourable except RadTan minus
Identity for Vina: significant deterioration at seed 1 and
non-significance at seed 42.}
\label{tab:perseed}
\begin{tabularx}{\linewidth}{@{}p{0.43\linewidth}>{\centering\arraybackslash}X>{\centering\arraybackslash}X>{\centering\arraybackslash}X@{}}
\toprule
\textbf{Metric} & \textbf{Seed 0} & \textbf{Seed 1} & \textbf{Seed 42}\\
\midrule
\multicolumn{4}{@{}l}{\textit{ESNN-Identity $-$ EGNN}}\\
Vina (kcal/mol) $\downarrow$ & $-0.555$ & $-0.352$ & $-0.586$\\
Intra-ligand clash ($\times10^{-3}$) $\downarrow$ & $-3.43$ & $-6.84$ & $-2.85$\\
Pocket clash $\downarrow$ & $-0.0139$ & $-0.0097$ & $-0.0115$\\
Median strain (kcal/mol) $\downarrow$ & $-12.9$ & $-35.9$ & $-21.3$\\
Bond-angle JS $\downarrow$ & $-0.0218$ & $-0.0553$ & $-0.0396$\\
IFP recovery $\uparrow$ & $+0.0100$ & $+0.0167$ & $+0.0167$\\
QED $\uparrow$ & $+0.0190$ & $+0.0126$ & $+0.0170$\\
\midrule
\multicolumn{4}{@{}l}{\textit{ESNN-RadTan $-$ EGNN}}\\
Vina (kcal/mol) $\downarrow$ & $-0.630$ & $-0.244$ & $-0.646$\\
Intra-ligand clash ($\times10^{-3}$) $\downarrow$ & $-4.51$ & $-8.23$ & $-4.96$\\
Pocket clash $\downarrow$ & $-0.0176$ & $-0.0164$ & $-0.0170$\\
Median strain (kcal/mol) $\downarrow$ & $-33.8$ & $-54.2$ & $-44.2$\\
Bond-angle JS $\downarrow$ & $-0.0841$ & $-0.0842$ & $-0.0914$\\
IFP recovery $\uparrow$ & $+0.0444$ & $+0.0389$ & $+0.0571$\\
QED $\uparrow$ & $+0.0385$ & $+0.0213$ & $+0.0468$\\
\midrule
\multicolumn{4}{@{}l}{\textit{ESNN-RadTan $-$ ESNN-Identity}}\\
Vina (kcal/mol) $\downarrow$ & $-0.036$ & $+0.105$ & $-0.099$\\
Intra-ligand clash ($\times10^{-3}$) $\downarrow$ & $-0.95$ & $-1.21$ & $-1.82$\\
Pocket clash $\downarrow$ & $-0.0028$ & $-0.0054$ & $-0.0056$\\
Median strain (kcal/mol) $\downarrow$ & $-22.9$ & $-16.5$ & $-21.7$\\
Bond-angle JS $\downarrow$ & $-0.0621$ & $-0.0293$ & $-0.0492$\\
IFP recovery $\uparrow$ & $+0.0333$ & $+0.0200$ & $+0.0437$\\
QED $\uparrow$ & $+0.0186$ & $+0.0087$ & $+0.0293$\\
\bottomrule
\end{tabularx}
\end{table}

\phantomsection
\label{app:ca}
\noindent\textbf{Coarse-Grained Diffusion.}
For diffusion with $C_\alpha$ conditioning, we examine which differences in absolute performance are statistically significant.
Table~\ref{tab:ca-updated-significance} complements
the absolute performance in Table~\ref{tab:fm-absolute} with the
significance outcomes for the three-architecture comparison.
RadTan improves all seven primary metrics relative
to EGNN across all three training seeds. Direct RadTan--Identity
paired effects are unavailable for this study.

\begin{table}[htbp]
\centering
\small
\setlength{\tabcolsep}{5pt}
\renewcommand{\arraystretch}{1.12}
\caption{\textbf{Statistical Outcomes under $C_\alpha$ Diffusion.}
B indicates a significant improvement in all three
training runs; W indicates at least one significant deterioration.
The least favourable outcome is retained across the relevant EGNN
controls.}
\label{tab:ca-updated-significance}
\begin{tabularx}{\linewidth}{@{}p{0.40\linewidth}*{2}{>{\centering\arraybackslash}X}@{}}
\toprule
\textbf{Metric} & \textbf{Identity $-$ EGNN} & \textbf{RadTan $-$ EGNN}\\
\midrule
Vina $\downarrow$ & B & B\\
Intra-ligand clash $\downarrow$ & W & B\\
Pocket clash $\downarrow$ & B & B\\
Median strain $\downarrow$ & W & B\\
Bond-angle JS $\downarrow$ & W & B\\
IFP recovery $\uparrow$ & B & B\\
QED $\uparrow$ & W & B\\
\bottomrule
\end{tabularx}
\end{table}

\phantomsection
\label{app:fm}
\noindent\textbf{Coarse-Grained Flow Matching.}
Keeping the $C_\alpha$ representation, we now turn to flow matching.
The direct comparisons in Table~\ref{tab:fm-perseed}
complement the aggregate results in Table~\ref{tab:fm-absolute}.
RadTan consistently improves intra-ligand clashes, bond-angle
divergence, IFP recovery and QED relative to Identity. Strain
and pocket clashes improve significantly in two runs each, while
docking differences are non-significant.

\begin{table}[htbp]
\centering
\scriptsize
\setlength{\tabcolsep}{3.5pt}
\renewcommand{\arraystretch}{1.12}
\caption{\textbf{Seed-Wise Paired Comparisons under $C_\alpha$ Flow Matching.}
Each entry reports the median paired difference, Holm-adjusted $p$-value
and statistical outcome (B/W/NS). Adjusted $p$-values below $10^{-100}$
are reported as ${<}10^{-100}$. Counts in the final panel include
reference-relative Vina.}
\label{tab:fm-perseed}

\begin{tabularx}{\linewidth}{
    @{}
    >{\raggedright\arraybackslash}p{0.25\linewidth}
    *{3}{>{\centering\arraybackslash}X}
    @{}
}
\toprule
\textbf{Metric}
& \textbf{Seed 0}
& \textbf{Seed 1}
& \textbf{Seed 42}\\
\midrule

\multicolumn{4}{@{}l}{
\textbf{ESNN-Identity $-$ EGNN}
}\\
\addlinespace[2pt]

$\downarrow$~Vina
& $-0.2389$; $0.0097$; B
& $-0.2645$; $0.0023$; B
& $-0.4616$; $4.1\times10^{-7}$; B\\

$\downarrow$~Intra-ligand clash
& $-0.006783$; ${<}10^{-100}$; B
& $-0.004023$; ${<}10^{-100}$; B
& $-0.001642$; $4.1\times10^{-63}$; B\\

$\downarrow$~Pocket clash
& $-0.02758$; ${<}10^{-100}$; B
& $-0.01487$; $2.6\times10^{-35}$; B
& $-0.03576$; ${<}10^{-100}$; B\\

$\downarrow$~Median strain
& $-25.35$; $2.3\times10^{-37}$; B
& $-27.95$; $1.5\times10^{-60}$; B
& $+9.919$; $5.2\times10^{-18}$; W\\

$\downarrow$~Bond-angle JS
& $-0.002661$; $0.0033$; B
& $-0.000514$; $0.23$; NS
& $+0.02908$; ${<}10^{-100}$; W\\

$\uparrow$~IFP recovery
& $+0.03529$; ${<}10^{-100}$; B
& $+0.0375$; ${<}10^{-100}$; B
& $+0.035$; ${<}10^{-100}$; B\\

$\uparrow$~QED
& $+0.02198$; $1\times10^{-96}$; B
& $+0.0282$; ${<}10^{-100}$; B
& $+0.006809$; $5\times10^{-12}$; B\\

\midrule
\multicolumn{4}{@{}l}{
\textbf{ESNN-RadTan $-$ EGNN}
}\\
\addlinespace[2pt]

$\downarrow$~Vina
& $-0.3193$; $0.0057$; B
& $-0.3831$; $1.6\times10^{-5}$; B
& $-0.6290$; $1.2\times10^{-9}$; B\\

$\downarrow$~Intra-ligand clash
& $-0.009844$; ${<}10^{-100}$; B
& $-0.004379$; ${<}10^{-100}$; B
& $-0.004111$; ${<}10^{-100}$; B\\

$\downarrow$~Pocket clash
& $-0.03187$; ${<}10^{-100}$; B
& $-0.03304$; $7.3\times10^{-87}$; B
& $-0.03469$; ${<}10^{-100}$; B\\

$\downarrow$~Median strain
& $-61.39$; ${<}10^{-100}$; B
& $-21.62$; $1\times10^{-30}$; B
& $-25.96$; $6.2\times10^{-56}$; B\\

$\downarrow$~Bond-angle JS
& $-0.05227$; ${<}10^{-100}$; B
& $-0.03213$; ${<}10^{-100}$; B
& $-0.03404$; ${<}10^{-100}$; B\\

$\uparrow$~IFP recovery
& $+0.05$; ${<}10^{-100}$; B
& $+0.05385$; ${<}10^{-100}$; B
& $+0.04211$; ${<}10^{-100}$; B\\

$\uparrow$~QED
& $+0.04072$; ${<}10^{-100}$; B
& $+0.06216$; ${<}10^{-100}$; B
& $+0.05362$; ${<}10^{-100}$; B\\

\midrule
\multicolumn{4}{@{}l}{
\textbf{ESNN-RadTan $-$ ESNN-Identity}
}\\
\addlinespace[2pt]

$\downarrow$~Vina
& $-0.07424$; $1.00$; NS
& $-0.1478$; $0.17$; NS
& $-0.1295$; $0.11$; NS\\

$\downarrow$~Intra-ligand clash
& $-0.002792$; ${<}10^{-100}$; B
& $-0.000407$; $0.0028$; B
& $-0.002414$; ${<}10^{-100}$; B\\

$\downarrow$~Pocket clash
& $-0.005538$; $1.3\times10^{-10}$; B
& $-0.01742$; $1.4\times10^{-77}$; B
& $+0.002359$; $0.11$; NS\\

$\downarrow$~Median strain
& $-34.48$; ${<}10^{-100}$; B
& $+3.40$; $0.0012$; W
& $-34.78$; ${<}10^{-100}$; B\\

$\downarrow$~Bond-angle JS
& $-0.05084$; ${<}10^{-100}$; B
& $-0.0322$; ${<}10^{-100}$; B
& $-0.06312$; ${<}10^{-100}$; B\\

$\uparrow$~IFP recovery
& $+0.01667$; $4.5\times10^{-42}$; B
& $+0.01562$; $1.5\times10^{-43}$; B
& $+0.009091$; $3\times10^{-19}$; B\\

$\uparrow$~QED
& $+0.01735$; $5\times10^{-69}$; B
& $+0.03337$; ${<}10^{-100}$; B
& $+0.04581$; ${<}10^{-100}$; B\\

\midrule
\multicolumn{4}{@{}l}{
\textbf{Summary of Statistical Outcomes (B/W/NS)}}\\
\addlinespace[2pt]

Identity $-$ EGNN
& 8/0/0 & 7/0/1 & 6/2/0\\

RadTan $-$ EGNN
& 8/0/0 & 8/0/0 & 8/0/0\\

RadTan $-$ Identity
& 6/0/2 & 5/1/2 & 5/0/3\\

\bottomrule
\end{tabularx}
\end{table}

\phantomsection
\label{app:fafm}
\noindent\textbf{Full-Atom Flow Matching.}
We next examine the same generative mechanism with a full-atom representation of the receptor.
Tables~\ref{tab:fafm-absolute} and~\ref{tab:fafm-strain}
report absolute per-seed performance and additional strain statistics.
Table~\ref{tab:fafm-perseed} gives the metric-level paired effects
against a common EGNN reference. RadTan significantly improves
intra-ligand clashes, pocket clashes, bond-angle divergence, IFP
recovery and QED against this reference across all three runs.
Strain improvements depend on the reference model, with RadTan's
observed strain medians ranging from 120.4 to 121.7\,kcal/mol.

\begin{table}[htbp]
\centering
\scriptsize
\setlength{\tabcolsep}{3pt}
\renewcommand{\arraystretch}{1.15}
\caption{\textbf{Extended Full-Atom Flow-Matching Performance.}
Per-seed pocket-level medians, including synthetic accessibility (SA),
diversity, uniqueness and novelty. Strain is given in
Table~\ref{tab:fafm-strain}. Docking uses the 130-pocket subset.}
\label{tab:fafm-absolute}

\begin{tabularx}{\linewidth}{
    @{}l c *{9}{>{\centering\arraybackslash}X}@{}
}
\toprule
\textbf{Architecture}
& \textbf{Seed}
& \textbf{QED} $\uparrow$
& \textbf{SA}
& \textbf{Div.}
& \textbf{Uniq.}
& \textbf{Nov.}
& \shortstack{\textbf{Ligand}\\\textbf{clash} $\downarrow$}
& \shortstack{\textbf{Pocket}\\\textbf{clash} $\downarrow$}
& \shortstack{\textbf{Angle}\\\textbf{JS} $\downarrow$}
& \textbf{Vina} $\downarrow$\\
\midrule

\multirow{3}{*}{EGNN}
& 0  & 0.441 & 0.619 & 0.849 & 0.999 & 0.983
     & 0.0119 & 0.282 & 0.402 & $-6.83$\\
& 1  & 0.435 & 0.623 & 0.852 & 0.999 & 0.985
     & 0.0110 & 0.280 & 0.391 & $-6.63$\\
& 42 & 0.433 & 0.628 & 0.858 & 0.999 & 0.981
     & 0.0095 & 0.285 & 0.388 & $-6.45$\\

\addlinespace[3pt]
\multirow{3}{*}{ESNN-Identity}
& 0  & 0.432 & 0.593 & 0.839 & 0.999 & 0.986
     & 0.0092 & 0.252 & 0.402 & $-6.90$\\
& 1  & 0.459 & 0.610 & 0.836 & 0.999 & 0.981
     & 0.0074 & 0.263 & 0.396 & $-6.73$\\
& 42 & 0.473 & 0.602 & 0.836 & 0.999 & 0.985
     & 0.0075 & 0.255 & 0.389 & $-6.69$\\

\addlinespace[3pt]
\multirow{3}{*}{ESNN-RadTan}
& 0  & 0.461 & 0.614 & 0.835 & 0.999 & 0.981
     & 0.0065 & 0.275 & 0.362 & $-6.77$\\
& 1  & 0.471 & 0.618 & 0.837 & 0.999 & 0.982
     & 0.0060 & 0.270 & 0.358 & $-6.59$\\
& 42 & 0.451 & 0.623 & 0.837 & 0.999 & 0.982
     & 0.0059 & 0.273 & 0.353 & $-6.77$\\

\bottomrule
\end{tabularx}

\vspace{6pt}

\begin{tabularx}{\linewidth}{
    @{}l c *{4}{>{\centering\arraybackslash}X}@{}
}
\toprule
\multicolumn{6}{@{}l}{
    \textit{Protein--Ligand Interaction Fingerprints}
}\\
\midrule
\textbf{Architecture}
& \textbf{Seed}
& \shortstack{\textbf{IFP}\\\textbf{recovery} $\uparrow$}
& \textbf{Tanimoto}
& \textbf{Contacts}
& \shortstack{\textbf{Hydrogen}\\\textbf{bonds}}\\
\midrule

\multirow{3}{*}{EGNN}
& 0  & 0.637 & 0.381 & 17.8 & 1.60\\
& 1  & 0.636 & 0.378 & 18.1 & 1.68\\
& 42 & 0.630 & 0.375 & 18.0 & 1.70\\

\addlinespace[3pt]
\multirow{3}{*}{ESNN-Identity}
& 0  & 0.675 & 0.394 & 18.5 & 1.75\\
& 1  & 0.675 & 0.399 & 18.5 & 1.80\\
& 42 & 0.689 & 0.400 & 19.2 & 1.75\\

\addlinespace[3pt]
\multirow{3}{*}{ESNN-RadTan}
& 0  & 0.675 & 0.402 & 18.8 & 2.00\\
& 1  & 0.693 & 0.401 & 19.0 & 1.93\\
& 42 & 0.681 & 0.399 & 19.2 & 2.00\\

\bottomrule
\end{tabularx}

\vspace{3pt}
\begin{minipage}{\linewidth}
\scriptsize
SA: synthetic accessibility; Div.: diversity;
Uniq.: uniqueness; Nov.: novelty.
IFP recovery denotes the fraction of reference-ligand
interactions recovered by generated molecules.
\end{minipage}
\end{table}

\begin{table}[htbp]
\centering
\small
\setlength{\tabcolsep}{5pt}
\renewcommand{\arraystretch}{1.15}
\caption{\textbf{Strain Energy and Reference-Seed Sensitivity
under Full-Atom Flow Matching.}
Absolute strain summaries and median paired pocket-level
differences against each EGNN reference seed are reported
in kcal/mol. Asterisks ($^{*}$) indicate statistical
significance following Holm correction, irrespective of
the direction of the effect. Negative paired differences
indicate lower strain energy relative to the corresponding
reference. Dashes denote unreported comparisons.
Paired effects are computed at the pocket level rather
than from differences between aggregate medians.}
\label{tab:fafm-strain}

\begin{tabularx}{\linewidth}{
    @{}lc *{5}{>{\centering\arraybackslash}X}@{}
}
\toprule
& & \multicolumn{2}{c}{\textbf{Absolute strain}}
& \multicolumn{3}{c@{}}{\textbf{Paired differences vs EGNN}}\\
\cmidrule(lr){3-4}
\cmidrule(l){5-7}

\textbf{Architecture}
& \textbf{Seed}
& \textbf{Median} $\downarrow$
& \textbf{Mean} $\downarrow$
& \textbf{Seed 0}
& \textbf{Seed 1}
& \textbf{Seed 42}\\
\midrule

\multirow{3}{*}{EGNN}
& 0  & 139.7 & 177.6 & -- & -- & --\\
& 1  & 125.4 & 155.6 & -- & -- & --\\
& 42 & 120.9 & 148.2 & -- & -- & --\\

\addlinespace[3pt]
\multirow{3}{*}{ESNN-Identity}
& 0  & 137.8 & 181.0
& $+0.22$ & $+13.33^{*}$ & $+16.38^{*}$\\
& 1  & 129.1 & 177.3
& $-8.06^{*}$ & $+4.25^{*}$ & $+8.03^{*}$\\
& 42 & 121.4 & 166.3
& $-16.96^{*}$ & $-3.95$ & $+0.99$\\

\addlinespace[3pt]
\multirow{3}{*}{ESNN-RadTan}
& 0  & 121.7 & 166.2
& $-19.09^{*}$ & $-5.13$ & $-2.24$\\
& 1  & 121.1 & 163.2
& $-16.26^{*}$ & $-2.67$ & $+0.62$\\
& 42 & 120.4 & 164.5
& $-16.08^{*}$ & $-0.08$ & $+1.8$\\

\bottomrule
\end{tabularx}
\end{table}

\begin{table}[htbp]
\centering
\scriptsize
\setlength{\tabcolsep}{3.5pt}
\renewcommand{\arraystretch}{1.15}
\caption{\textbf{Seed-Wise Paired Comparisons under Full-Atom Flow Matching.}
Median paired differences against the common EGNN reference (seed 42).
Asterisks indicate Holm significance over 256 comparisons, irrespective
of effect direction. The bond-length diagnostic is reported separately
from the seven primary metrics.}
\label{tab:fafm-perseed}

\begin{tabularx}{\linewidth}{
    @{}
    >{\raggedright\arraybackslash}p{0.23\linewidth}
    *{6}{>{\centering\arraybackslash}X}
    @{}
}
\toprule
& \multicolumn{3}{c}{\textbf{ESNN-Identity $-$ EGNN}}
& \multicolumn{3}{c@{}}{\textbf{ESNN-RadTan $-$ EGNN}}\\
\cmidrule(lr){2-4}
\cmidrule(l){5-7}

\textbf{Metric}
& \textbf{Seed 0}
& \textbf{Seed 1}
& \textbf{Seed 42}
& \textbf{Seed 0}
& \textbf{Seed 1}
& \textbf{Seed 42}\\
\midrule

\multicolumn{7}{@{}l}{\textit{Primary Evaluation Metrics}}\\
\addlinespace[2pt]

$\downarrow$~Vina
& $-0.201$
& $-0.261^{*}$
& $-0.098$
& $-0.284$
& $-0.149$
& $-0.202$\\

$\downarrow$~Intra-ligand clash
& $-0.0002$
& $-0.0018^{*}$
& $-0.0017^{*}$
& $-0.0027^{*}$
& $-0.0029^{*}$
& $-0.0033^{*}$\\

$\downarrow$~Pocket clash
& $-0.0190^{*}$
& $-0.0120^{*}$
& $-0.0159^{*}$
& $-0.0066^{*}$
& $-0.0104^{*}$
& $-0.0053^{*}$\\

$\downarrow$~Median strain
& $+16.4^{*}$
& $+8.03^{*}$
& $+0.99$
& $-2.24$
& $+0.62$
& $+1.8$\\

$\downarrow$~Bond-angle JS
& $+0.0105^{*}$
& $+0.0048^{*}$
& $-0.0022$
& $-0.0253^{*}$
& $-0.0287^{*}$
& $-0.0324^{*}$\\

$\uparrow$~IFP recovery
& $+0.038^{*}$
& $+0.040^{*}$
& $+0.052^{*}$
& $+0.050^{*}$
& $+0.056^{*}$
& $+0.050^{*}$\\

$\uparrow$~QED
& $+0.0038$
& $+0.023^{*}$
& $+0.038^{*}$
& $+0.027^{*}$
& $+0.037^{*}$
& $+0.019^{*}$\\

\midrule
\multicolumn{7}{@{}l}{\textit{Additional Geometric Diagnostic}}\\
\addlinespace[2pt]

$\downarrow$~Bond-length JS
& $+0.045^{*}$
& $+0.019^{*}$
& $+0.021^{*}$
& $+0.002$
& $-0.0074^{*}$
& $+0.028^{*}$\\

\bottomrule
\end{tabularx}
\end{table}

Aggregate comparisons across EGNN and Identity references are
summarised in Table~\ref{tab:fafm-transport-counts}. The reported
counts suggest less consistent incremental gains from learned
transport than under full-atom diffusion or $C_\alpha$ flow
matching. Metric-level RadTan--Identity effects are unavailable.

\begin{table}[htbp]
\centering
\small
\setlength{\tabcolsep}{5pt}
\renewcommand{\arraystretch}{1.12}
\caption{\textbf{Full-Atom Flow-Matching Statistical Outcomes.}
Reported B/W/NS counts against each reference run, using the
original eight-column convention. The counts are descriptive
summaries of the available statistical records and do not identify
which metrics improve across all reference runs
(Appendices~\ref{app:perseed} and~\ref{app:release}).}
\label{tab:fafm-transport-counts}
\begin{tabularx}{\linewidth}{@{}l c *{3}{>{\centering\arraybackslash}X}c@{}}
\toprule
\textbf{Architecture} & \textbf{Seed} & \textbf{Ref. 0} & \textbf{Ref. 1} & \textbf{Ref. 42} & \shortstack{\textbf{Least}\\\textbf{favourable}}\\
\midrule
\multicolumn{6}{@{}l}{\textit{Against EGNN references}}\\
\multirow{3}{*}{ESNN-Identity}
 & 0  & 4/1/3 & 3/2/3 & 2/2/4 & 2/2/4\\
 & 1  & 6/0/2 & 4/2/2 & 6/2/0 & 4/2/2\\
 & 42 & 6/0/2 & 5/0/3 & 4/0/4 & 4/0/4\\
\addlinespace
\multirow{3}{*}{ESNN-RadTan}
 & 0  & 6/0/2 & 5/0/3 & 5/0/3 & 5/0/3\\
 & 1  & 6/0/2 & 5/0/3 & 5/0/3 & 5/0/3\\
 & 42 & 5/0/3 & 5/0/3 & 5/0/3 & 5/0/3\\
\midrule
\multicolumn{6}{@{}l}{\textit{Against ESNN-Identity references}}\\
\multirow{3}{*}{ESNN-RadTan}
 & 0  & 5/1/2 & 4/1/3 & 2/2/4 & 2/2/4\\
 & 1  & 5/1/2 & 5/0/3 & 2/1/5 & 2/1/5\\
 & 42 & 5/1/2 & 4/2/2 & 2/2/4 & 2/2/4\\
\bottomrule
\end{tabularx}
\end{table}

\begin{figure}[htbp]
\centering
\includegraphics[width=\linewidth]{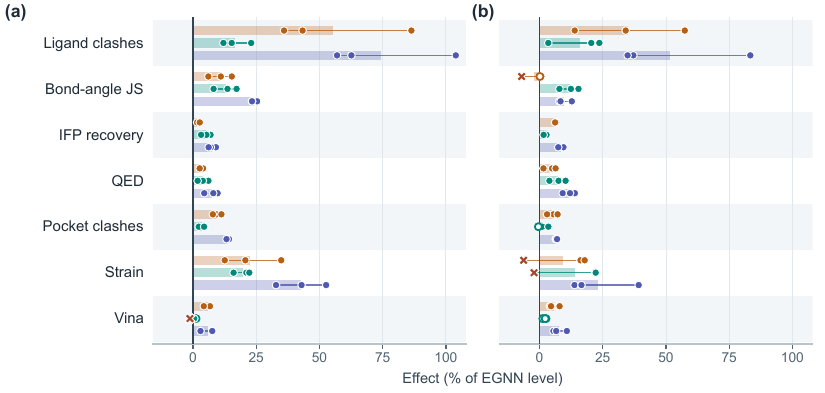}\par
\panelsubcaption{0.48\linewidth}{Full-atom diffusion.}\hfill
\panelsubcaption{0.48\linewidth}{$C_\alpha$ flow matching.}
\caption{\textbf{Seed-Wise Architectural Contrasts.}
Identity--EGNN (orange), RadTan--Identity (teal), and RadTan--EGNN
(indigo). Bars average paired median effects normalised by the magnitude
of the corresponding EGNN summary; positive values indicate improvement.
Lines span the observed seed-wise ranges, not confidence intervals.
The normalisation is for display and does not decompose architectural gains.
Filled circles, hollow circles and red crosses denote significant
improvement, non-significance and significant deterioration, respectively.}
\label{fig:decomposition}
\end{figure}

\noindent\textbf{Architectural Contrasts Across Settings.}
To account for differences in evaluation protocols, we compare the effects estimated within each setting.
Table~\ref{tab:transport-summary} and
Figure~\ref{fig:decomposition} compare the two settings with
complete direct metric-level transport effects.

\begin{table}[htbp]
\centering
\footnotesize
\setlength{\tabcolsep}{4pt}
\renewcommand{\arraystretch}{1.12}
\caption{\textbf{Incremental Contribution of Learned Transport.}
Observed ranges of paired median differences (RadTan minus Identity)
across three runs, with the number of significant improvements in
parentheses. Ranges are descriptive, not confidence intervals.}
\label{tab:transport-summary}
\begin{tabularx}{\linewidth}{@{}p{0.30\linewidth}>{\centering\arraybackslash}X>{\centering\arraybackslash}X@{}}
\toprule
\textbf{Metric} & \shortstack{\textbf{Full-atom}\\\textbf{diffusion}} & \shortstack{\textbf{$C_\alpha$ flow}\\\textbf{matching}}\\
\midrule
Vina (kcal/mol) $\downarrow$ & $[-0.099,+0.105]$ (1/3) & $[-0.148,-0.074]$ (0/3)\\
Intra-ligand clash ($\times10^{-3}$) $\downarrow$ & $[-1.82,-0.95]$ (3/3) & $[-2.792,-0.407]$ (3/3)\\
Pocket clash $\downarrow$ & $[-0.0056,-0.0028]$ (3/3) & $[-0.0174,+0.0024]$ (2/3)\\
Median strain (kcal/mol) $\downarrow$ & $[-22.9,-16.5]$ (3/3) & $[-34.78,+3.40]$ (2/3)\\
Bond-angle JS $\downarrow$ & $[-0.062,-0.029]$ (3/3) & $[-0.0631,-0.0322]$ (3/3)\\
IFP recovery $\uparrow$ & $[+0.020,+0.044]$ (3/3) & $[+0.0091,+0.0167]$ (3/3)\\
QED $\uparrow$ & $[+0.0087,+0.029]$ (3/3) & $[+0.0174,+0.0458]$ (3/3)\\
\bottomrule
\end{tabularx}
\end{table}

\FloatBarrier
\subsection{Architectural Ablations}
\label{app:ablations}

We next examine how the choice of transport map, the aggregation rule and the treatment of vector features and coordinates contribute to the preceding results.

\phantomsection
\label{app:families}
\noindent\textbf{Transport Parameterisations.}
We first vary the transport map while keeping the aggregation rule fixed.
We compare the transport families defined in
Table~\ref{tab:transport-definitions} under full-atom diffusion.
All ESNN variants use attention, two vector feature groups and
$b=4$\,\AA{}, with parameter counts between 3.572M and 3.669M.
The EGNN references have 1.054M, 3.638M and 3.640M parameters.
In this single-seed comparison, every ESNN variant improves all
eight evaluation columns against each EGNN reference
(Table~\ref{tab:families}). Diagonal and RadTan improve six
columns relative to Identity, suggesting that learned channel
modulation can be beneficial even without spatial anisotropy.
The single-seed results do not establish a ranking of transport
families.

\begin{table}[htbp]
\centering
\small
\setlength{\tabcolsep}{4pt}
\renewcommand{\arraystretch}{1.12}
\caption{\textbf{Alternative Transport Configurations and Statistical Outcomes.}
Single-seed full-atom diffusion (seed 42). B/W/NS counts cover eight
evaluation columns, including reference-relative Vina. ESNN outcomes
against EGNN hold separately for all three references. Norm denotes
coordinate-input normalisation.}
\label{tab:families}
\begin{tabularx}{\linewidth}{@{}p{0.27\linewidth}>{\centering\arraybackslash}X>{\centering\arraybackslash}X>{\centering\arraybackslash}X>{\centering\arraybackslash}X>{\centering\arraybackslash}X@{}}
\toprule
\textbf{Architecture} & \textbf{Width} & \textbf{Layers} & \textbf{Norm} & \textbf{vs EGNN} & \textbf{vs Identity}\\
\midrule
EGNN (small) & 128 & 5 & -- & Reference & --\\
EGNN (primary) & 242 & 5 & -- & Reference & --\\
EGNN (deep) & 221 & 6 & -- & Reference & --\\
ESNN-Identity & 126 & 6 & Yes & 8/0/0 & Reference\\
ESNN-Diagonal & 94 & 6 & Yes & 8/0/0 & 6/0/2\\
ESNN-Bundle & 94 & 6 & Yes & 8/0/0 & 5/1/2\\
ESNN-Unified & 100 & 6 & No & 8/0/0 & 5/0/3\\
ESNN-Unified & 100 & 6 & Yes & 8/0/0 & 5/0/3\\
ESNN-RadTan & 104 & 6 & Yes & 8/0/0 & 6/0/2\\
\bottomrule
\end{tabularx}
\end{table}

\begin{figure}[htbp]
\centering
\includegraphics[width=\linewidth]{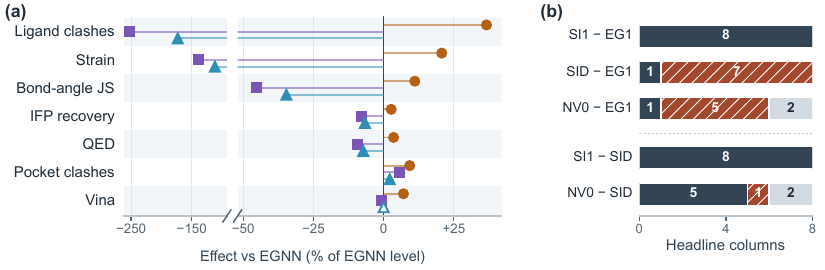}\par
\panelsubcaption{0.58\linewidth}{Normalised paired effects.}\hfill
\panelsubcaption{0.36\linewidth}{Statistical outcomes.}
\caption{\textbf{Aggregation and Vector-Feature Ablations.}
\textbf{(a)} Paired effects relative to EGNN, normalised by the magnitude
of its full-atom diffusion score; positive values are favourable.
Circles (SI1), squares (SID) and triangles (NV0) denote Identity
with attention, Identity with degree aggregation and degree aggregation
without vectors, respectively. The axis is broken between $-92\%$
and $-52\%$; filled and hollow markers indicate significant and
non-significant effects. \textbf{(b)} B/W/NS counts (dark slate,
hatched red and light grey, respectively) over eight evaluation
columns, including reference-relative Vina. EG1 denotes the primary
EGNN reference.}
\label{fig:controls}
\end{figure}

\noindent\textbf{Aggregation and Vector Representations.}
Fixing transport to the identity allows us to examine aggregation and vector features separately.
In a single-seed full-atom diffusion ablation, we compare
attention and degree aggregation under identity transport, with a further degree-based variant without vector
features. All ESNN configurations use coordinate-input normalisation
and $b=4$\,\AA{}; widths are adjusted to maintain comparable parameter
counts (Table~\ref{tab:aggregation-arms}). Attention significantly
outperforms degree aggregation across all eight evaluation columns.
Removing vectors under degree aggregation improves five columns,
worsens one and leaves two non-significant relative to the vector-based
degree variant. Neither degree variant matches the attention-based
model's performance against EGNN (Figure~\ref{fig:controls} and
Table~\ref{tab:aggregation-effects}). These configurations do not
independently isolate attention and vector features.

\begin{table}[htbp]
\centering
\small
\setlength{\tabcolsep}{4pt}
\renewcommand{\arraystretch}{1.12}
\caption{\textbf{Aggregation and Vector-Feature Configurations.} EGNN uses five layers; all identity-transport variants use six layers.}
\label{tab:aggregation-arms}
\begin{tabularx}{\linewidth}{@{}p{0.30\linewidth}>{\raggedright\arraybackslash}X>{\centering\arraybackslash}X>{\centering\arraybackslash}X>{\centering\arraybackslash}X@{}}
\toprule
\textbf{Architecture} & \textbf{Aggregation} & \shortstack{\textbf{Vector}\\\textbf{groups}} & \textbf{Width} & \shortstack{\textbf{Params.}\\\textbf{(M)}}\\
\midrule
EGNN & Sigmoid gating & -- & 242 & 3.64\\
ESNN-Identity & Attention & 2 & 126 & 3.67\\
ESNN-Identity & Degree & 2 & 156 & 3.67\\
ESNN-Identity (no vectors) & Degree & 0 & 236 & 3.66\\
\bottomrule
\end{tabularx}
\end{table}

\begin{table}[htbp]
\centering
\small
\setlength{\tabcolsep}{4pt}
\renewcommand{\arraystretch}{1.12}
\caption{\textbf{Paired Effects of Aggregation and Vector Features.}
Median pocket-level differences relative to the primary EGNN (seed 42).
B/W/NS denote significant improvement, deterioration and non-significance.}
\label{tab:aggregation-effects}
\begin{tabularx}{\linewidth}{@{}p{0.32\linewidth}>{\centering\arraybackslash}X>{\centering\arraybackslash}X>{\centering\arraybackslash}X@{}}
\toprule
\textbf{Metric} & \textbf{Attention} & \textbf{Degree} & \shortstack{\textbf{Degree}\\\textbf{(no vectors)}}\\
\midrule
Vina $\downarrow$ & $-0.586$ B & $+0.075$ W & $+0.001$ NS\\
Intra-ligand clash $\downarrow$ & $-0.0029$ B & $+0.0200$ W & $+0.0137$ W\\
Pocket clash $\downarrow$ & $-0.0115$ B & $-0.0072$ B & $-0.0027$ B\\
Median strain $\downarrow$ & $-21.3$ B & $+142.8$ W & $+115.0$ W\\
Bond-angle JS $\downarrow$ & $-0.040$ B & $+0.164$ W & $+0.125$ W\\
IFP recovery $\uparrow$ & $+0.017$ B & $-0.050$ W & $-0.042$ W\\
QED $\uparrow$ & $+0.017$ B & $-0.045$ W & $-0.035$ W\\
\bottomrule
\end{tabularx}
\end{table}

\phantomsection
\label{app:norm}
\noindent\textbf{Coordinate-Input Normalisation.}
We next consider how the scale of the input coordinates affects the Unified model.
Two Unified models with width 100, six layers and
$b=4$\,\AA{} differ only in coordinate-input normalisation.
The normalised model significantly improves four of the seven
primary metrics (Table~\ref{tab:norm}).

\begin{table}[htbp]
\centering
\small
\setlength{\tabcolsep}{4pt}
\renewcommand{\arraystretch}{1.12}
\caption{\textbf{Effect of Coordinate-Input Normalisation.}
Median paired differences for normalised minus unnormalised Unified
transport (seed 42). Reference-relative Vina is also non-significant.}
\label{tab:norm}
\begin{tabularx}{\linewidth}{@{}p{0.42\linewidth}>{\centering\arraybackslash}X>{\centering\arraybackslash}X@{}}
\toprule
\textbf{Metric} & \textbf{Paired difference} & \textbf{Outcome}\\
\midrule
Vina $\downarrow$ & NR & NS\\
Intra-ligand clash $\downarrow$ & $-0.0001$ & B\\
Pocket clash $\downarrow$ & $-0.0027$ & B\\
Median strain $\downarrow$ & $-2.06$ & B\\
Bond-angle JS $\downarrow$ & NR & NS\\
IFP recovery $\uparrow$ & NR & NS\\
QED $\uparrow$ & $+0.0105$ & B\\
\bottomrule
\end{tabularx}
\end{table}

\phantomsection
\label{app:saturation}
\noindent\textbf{Coordinate-Update Bounds.}
We turn from the coordinates supplied to the network to the size of the updates predicted by RadTan.
Two RadTan models (width 104, six layers) are trained
for 200 epochs at the same seed with $b=1$\,\AA{} and
$b=4$\,\AA{}, respectively. A third evaluation increases the
inference bound of the first model to 4\,\AA{} without retraining.
We denote the scalar pre-activation in Eq.~\eqref{eq:kinematic}
by $w_{ij}^{(\ell)}=u_\theta(c_{ij}^{(\ell)})$.
Measurements use eight validation batches and the final training
checkpoints, before checkpoint averaging.

\begin{table}[htbp]
\centering
\small
\setlength{\tabcolsep}{4pt}
\renewcommand{\arraystretch}{1.12}
\caption{\textbf{Coordinate-Head Saturation and Displacement.}
The second configuration changes only the inference bound; the third
uses independently trained weights. Saturated-edge fractions are
reported using the original evaluation criterion.}
\label{tab:saturation}
\begin{tabularx}{\linewidth}{@{}p{0.40\linewidth}>{\centering\arraybackslash}X>{\centering\arraybackslash}X>{\centering\arraybackslash}X@{}}
\toprule
\textbf{Configuration} & \textbf{Mean $|w|$} & \shortstack{\textbf{Saturated}\\\textbf{edges}} & \shortstack{\textbf{Mean disp.}\\\textbf{(\AA{})}}\\
\midrule
Trained at $b=1$ & 0.985 & 12.20\% & 0.282\\
Same weights, inference $b=4$ & 1.005 & 12.70\% & 1.130\\
Trained at $b=4$ & 0.122 & 0.01\% & 0.265\\
\bottomrule
\end{tabularx}
\end{table}

Increasing the bound only at inference increases
mean displacement from 0.282 to 1.130\,\AA{}. Training with the
larger bound instead produces smaller pre-activations and lower
reported saturation, with mean displacement of 0.265\,\AA{} (Table~\ref{tab:saturation}).
This suggests that the coordinate head adapts to its training bound.
The saturation threshold is not documented in the available summary,
and the original final checkpoints are no longer retained.

\FloatBarrier
\subsection{Molecular Validity and Computational Efficiency}

We complement the pocket-level results with checks on individual molecules and estimates of the time required to generate them.

\phantomsection
\label{app:pb}
\noindent\textbf{Chemical and Physical Validity.}
Interpreting the PoseBusters pass rates requires specifying how missing and ungraded molecules enter the denominator.
For $C_\alpha$ flow matching, PoseBusters all-check
pass fractions count certified passes among all 2{,}600 requested
molecules per model and seed, including ungraded or missing molecules
in the denominator (Table~\ref{tab:fm-posebusters}). Energy evaluation
uses a 300\,s per-molecule limit, with timeouts treated as unevaluable.
No overall-pass comparison is statistically significant.
The median per-pocket all-check pass fraction is zero in every run.
RadTan exhibits lower pass rates for the non-aromatic-ring non-flatness
check relative to EGNN in all three runs.

\begin{table}[htbp]
\centering
\small
\caption{\textbf{Physical Validity under $C_\alpha$ Flow Matching.}
Certified all-check pass rates (mean $\pm$ sample standard deviation
across three seeds) over 2{,}600 requested molecules per model and seed.
Overall-pass comparisons are non-significant.}
\label{tab:fm-posebusters}
\setlength{\tabcolsep}{8pt}
\renewcommand{\arraystretch}{1.15}
\begin{tabular}{@{}lc@{}}
\toprule
\textbf{Architecture}
& \textbf{All-check pass rate (\%) $\uparrow$}\\
\midrule
EGNN & $2.115\pm0.154$\\
ESNN-Identity & $2.756\pm0.135$\\
ESNN-RadTan & $2.923\pm0.038$\\
\bottomrule
\end{tabular}
\end{table}

The full-atom flow-matching evaluation uses 22 individual
PoseBusters checks and their conjunction over 130 pockets. Overall
validity does not differ significantly between architectures
(Table~\ref{tab:fafm-posebusters}). RadTan exhibits lower bond-length
pass rates across all three runs relative to EGNN, and a lower
bond-angle pass rate in one run. The pocket-aggregated pass rates
are not directly comparable with the requested-molecule fractions
reported for $C_\alpha$ flow matching.

\begin{table}[htbp]
\centering
\small
\setlength{\tabcolsep}{8pt}
\renewcommand{\arraystretch}{1.15}
\caption{\textbf{Physical Validity under Full-Atom Flow Matching.}
Pocket-aggregated PoseBusters all-check pass rates across three seeds.
No overall-pass comparison is statistically significant.}
\label{tab:fafm-posebusters}

\begin{tabularx}{\linewidth}{
    @{}l *{4}{>{\centering\arraybackslash}X}@{}
}
\toprule
\textbf{Architecture}
& \textbf{Seed 0}
& \textbf{Seed 1}
& \textbf{Seed 42}
& \textbf{Mean} $\uparrow$\\
\midrule
EGNN
& 0.122 & 0.115 & 0.108 & 0.115\\
ESNN-Identity
& 0.127 & 0.117 & 0.120 & 0.121\\
ESNN-RadTan
& 0.114 & 0.111 & 0.106 & 0.110\\
\bottomrule
\end{tabularx}
\end{table}

\noindent\textbf{Computational Efficiency and Chemical Characteristics.}
We next consider sampling time alongside the chemical properties of the unfiltered outputs.
Table~\ref{tab:fm-cost} reports the additional chemical
characteristics and sampling times under $C_\alpha$ flow matching.
The ESNN variants show greater unfiltered connectivity but lower
unfiltered validity and diversity than EGNN. Score-only median Vina
values are reported separately from the best locally optimised scores
in Table~\ref{tab:fm-absolute}; the two summaries also differ in their
aggregation. No paired significance results are available for the
score-only summaries.

\begin{table}[t]
\centering
\small
\caption{\textbf{Computational Efficiency and Molecular Characteristics under $C_\alpha$ Flow Matching.}
Sampling time is reported as mean $\pm$ sample standard deviation across
three seeds. Connectivity and validity are measured before filtering;
score-only Vina evaluates unoptimised poses.}
\label{tab:fm-cost}
\setlength{\tabcolsep}{5pt}
\renewcommand{\arraystretch}{1.15}

\begin{tabularx}{\linewidth}{
    @{}
    >{\raggedright\arraybackslash}p{0.36\linewidth}
    *{3}{>{\centering\arraybackslash}X}
    @{}
}
\toprule
\textbf{Metric}
& \textbf{EGNN}
& \textbf{ESNN-Identity}
& \textbf{ESNN-RadTan}\\
\midrule

\multicolumn{4}{@{}l}{\textit{Computational Efficiency}}\\
\addlinespace[2pt]

Sampling time (s per pocket)
& $4.055\pm0.164$
& $15.52\pm0.56$
& $17.03\pm0.75$\\

\midrule
\multicolumn{4}{@{}l}{\textit{Molecular Characteristics}}\\
\addlinespace[2pt]

Within-pocket chemical diversity
& $0.846$
& $0.833$
& $0.831$\\

Unfiltered molecular connectivity
& $0.794$
& $0.872$
& $0.933$\\

Unfiltered molecular validity
& $0.967$
& $0.944$
& $0.944$\\

Heavy atoms per molecule
& $16.42$
& $16.65$
& $16.98$\\

Score-only median Vina (kcal/mol)
& $\approx{+}34.5$
& $\approx{+}30.5$
& $\approx{+}30.5$\\

\bottomrule
\end{tabularx}
\end{table}

\subsection{Reproducibility}
\label{app:release}
\label{app:campaigns}

To ensure reproducibility and fair comparisons, we adopt
a consistent experimental protocol across all architectures,
keeping data partitions, training, sampling and evaluation
settings fixed within each generative setting, unless
otherwise specified. Molecular evaluation is performed using
PoseBusters 0.6.5, ProLIF 2.0.3, MDAnalysis 2.7.0 and
RDKit 2024.09.6. All architectural comparisons use the same
receptor pockets and matched random seeds where applicable.
\section{Qualitative Molecular Generation and Sampling Trajectories}
\label{app:visuals}

We illustrate full-atom flow matching with
ESNN-RadTan on two protein--ligand complexes, 3RFM--CFF
and 5NDU--8V2 (the latter shown in
Figure~\ref{fig:receptor-representations}). Three samples
are generated per pocket using 500 Euler steps and a
sampling seed of 42, with ligand sizes fixed to the
reference heavy-atom counts of 14 and 49, respectively.

\begin{figure}[htbp]
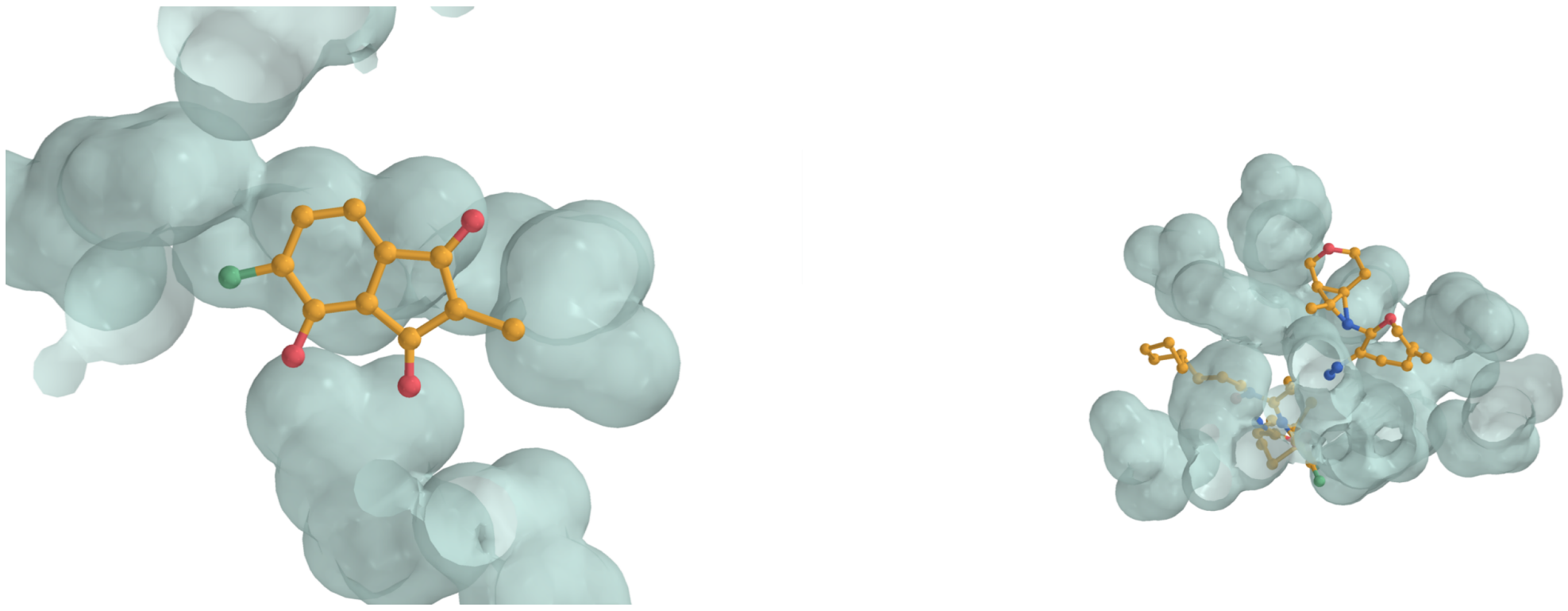

\centering
\figurepanel{0.48\linewidth}{viewport=407 42 766 311,clip}{selected/context_3rfm.pdf}{3RFM: one component.}\hfill
\figurepanel{0.48\linewidth}{viewport=407 42 766 311,clip}{selected/context_5ndu.pdf}{5NDU: four components.}
\caption{\textbf{Generated Ligands under Full-Atom Receptor Conditioning.}
First sample from each pocket, shown within the
receptor van der Waals envelopes. The 5NDU output contains four
disconnected components. Neither structure is relaxed or docked.}
\label{fig:generated-poses}
\end{figure}

\begin{figure}[p]
\centering
\begin{minipage}{0.94\linewidth}\centering
\svgfigurepanel{0.32\linewidth}{selected/panels/draws_3rfm_01.png}{Pose, draw 1; 1 component.}\hfill
\svgfigurepanel{0.32\linewidth}{selected/panels/draws_3rfm_02.png}{Pose, draw 2; 1 component.}\hfill
\svgfigurepanel{0.32\linewidth}{selected/panels/draws_3rfm_03.png}{Pose, draw 3; 1 component.}\par\smallskip
\svgfigurepanel{0.32\linewidth}{selected/panels/draws_3rfm_04.png}{Graph, draw 1.}\hfill
\svgfigurepanel{0.32\linewidth}{selected/panels/draws_3rfm_05.png}{Graph, draw 2.}\hfill
\svgfigurepanel{0.32\linewidth}{selected/panels/draws_3rfm_06.png}{Graph, draw 3.}\par\smallskip
\includegraphics[width=\linewidth,viewport=0 0 864 28,clip]{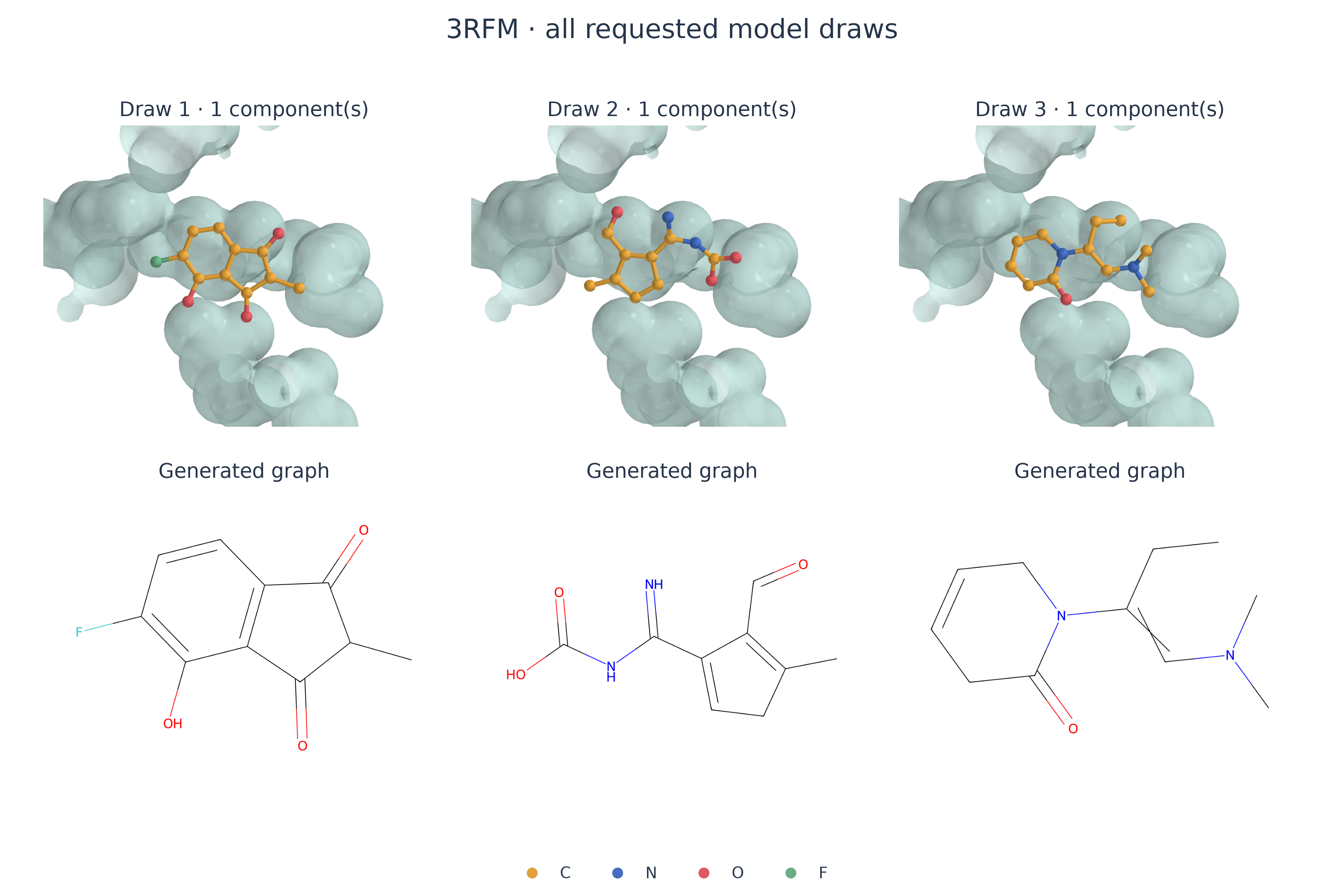}
\end{minipage}
\caption{\textbf{Generated Molecular Structures for 3RFM--CFF.} Three sampled ligands visualised within the receptor environment (top) and as reconstructed molecular graphs (bottom). Each ligand contains 14 heavy atoms and one connected component. Camera and scale are fixed across the three examples.}
\label{fig:all-draws-3rfm}
\end{figure}

\begin{figure}[p]
\centering
\begin{minipage}{0.94\linewidth}\centering
\svgfigurepanel{0.32\linewidth}{selected/panels/draws_5ndu_01.png}{Pose, draw 1; 4 components.}\hfill
\svgfigurepanel{0.32\linewidth}{selected/panels/draws_5ndu_02.png}{Pose, draw 2; 7 components.}\hfill
\svgfigurepanel{0.32\linewidth}{selected/panels/draws_5ndu_03.png}{Pose, draw 3; 1 component.}\par\smallskip
\svgfigurepanel{0.32\linewidth}{selected/panels/draws_5ndu_04.png}{Graph, draw 1.}\hfill
\svgfigurepanel{0.32\linewidth}{selected/panels/draws_5ndu_05.png}{Graph, draw 2.}\hfill
\svgfigurepanel{0.32\linewidth}{selected/panels/draws_5ndu_06.png}{Graph, draw 3.}\par\smallskip
\includegraphics[width=\linewidth,viewport=0 0 864 28,clip]{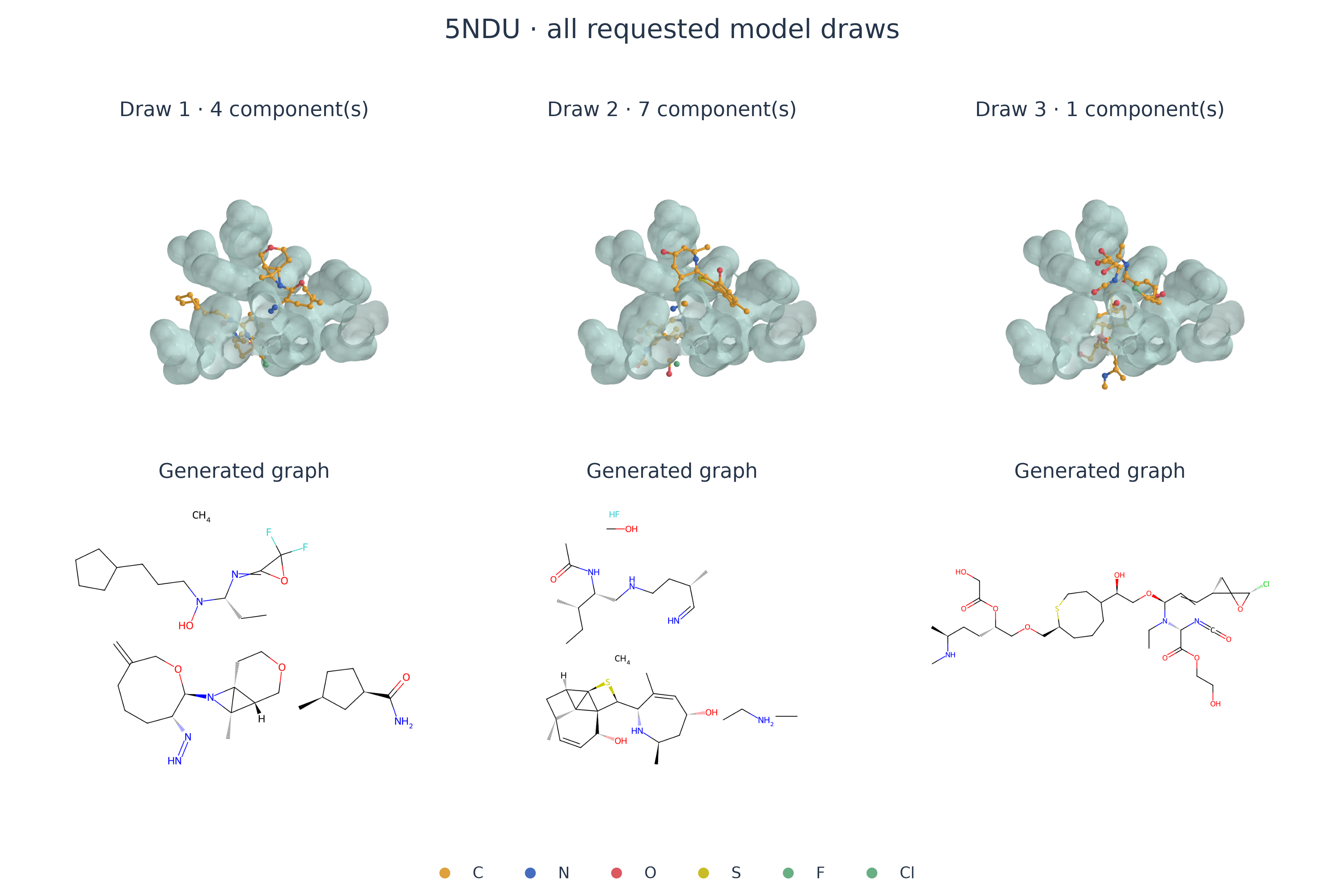}
\end{minipage}
\caption{\textbf{Generated Molecular Structures for 5NDU--8V2.} Three sampled ligands and their reconstructed molecular graphs, following the conventions of Figure~\ref{fig:all-draws-3rfm}. Each output contains 49 heavy atoms, with four, seven and one connected components, respectively. All components are retained.}
\label{fig:all-draws-5ndu}
\end{figure}

\noindent\textbf{Generated Molecular Structures.}
Figure~\ref{fig:generated-poses} shows the first
sample from each pocket, while Figures~\ref{fig:all-draws-3rfm}
and~\ref{fig:all-draws-5ndu} show all six samples and their
reconstructed molecular graphs. All six reconstructed outputs
pass sanitisation. The visualisations retain all molecular
components, with coordinates shown in the receptor frame
without docking or relaxation. Component counts are reported
in the figures. Receptor surfaces represent smoothed
van der Waals envelopes. Gold, blue, red, yellow and green
denote carbon, nitrogen, oxygen, sulphur and fluorine/chlorine,
respectively, in the three-dimensional endpoint views.

\begin{figure}[p]
\centering
\begin{minipage}{0.74\linewidth}\centering
\includegraphics[width=\linewidth,trim=0 0 0 48,clip]{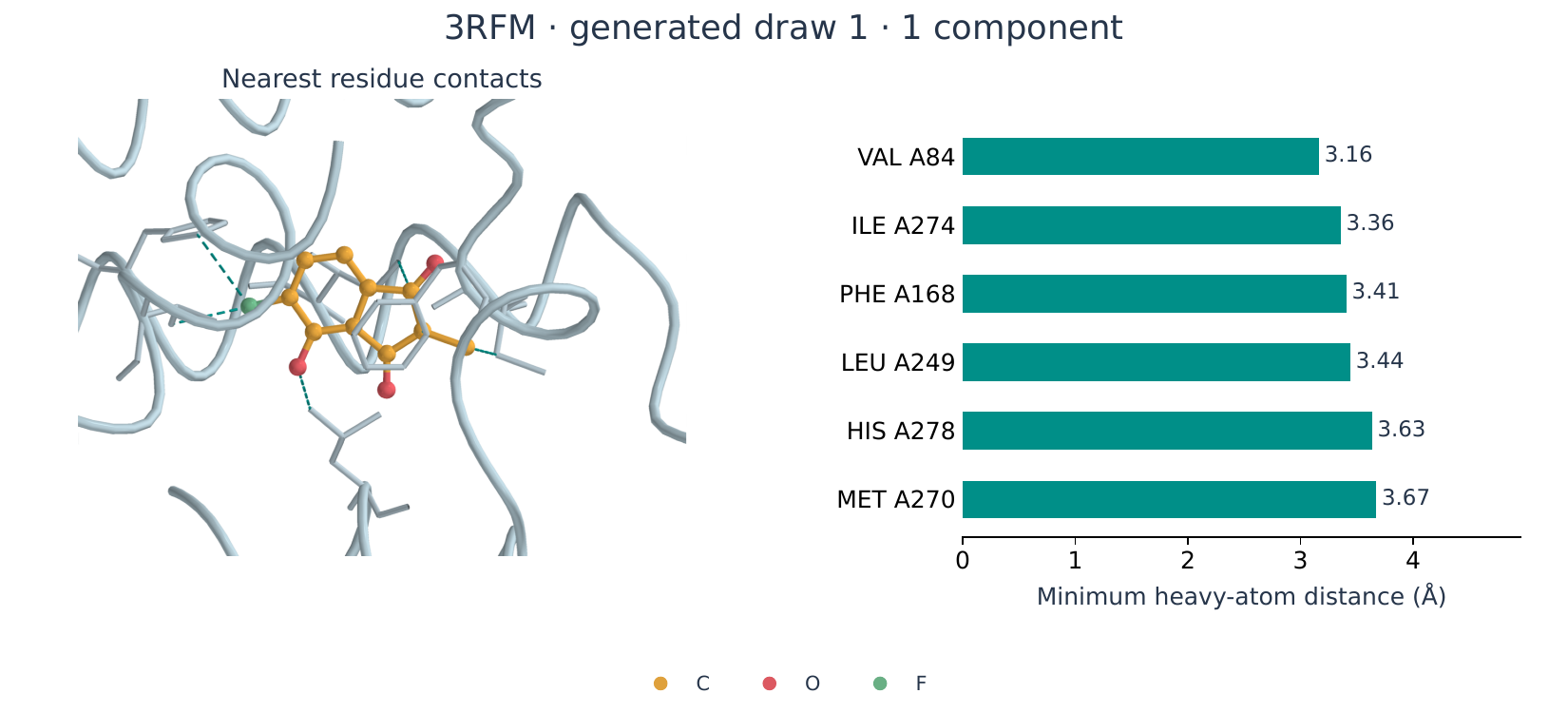}\par
\panelsubcaption{0.48\linewidth}{3RFM: nearest-residue view.}\hfill
\panelsubcaption{0.48\linewidth}{3RFM: minimum heavy-atom distances.}\par\smallskip
\includegraphics[width=\linewidth,trim=0 0 0 48,clip]{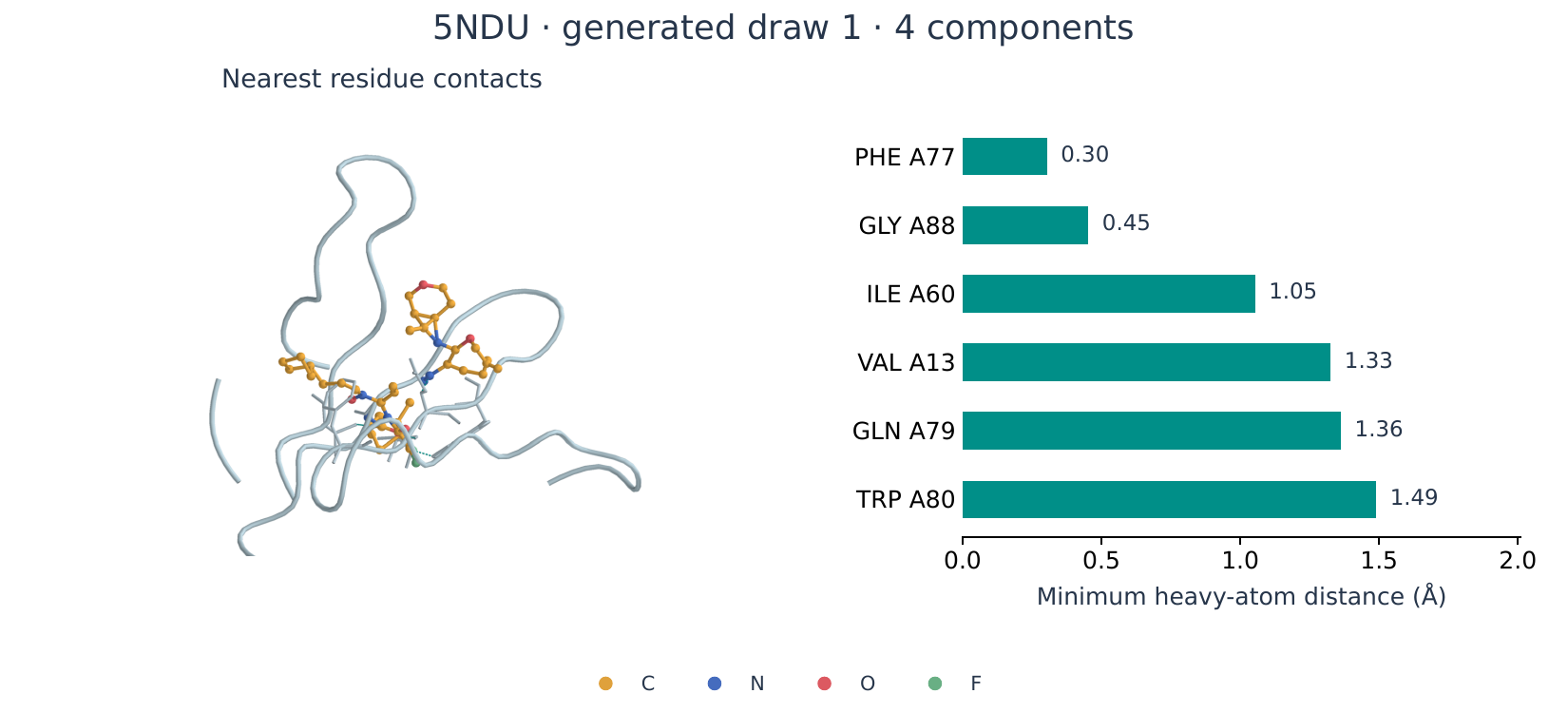}\par
\panelsubcaption{0.48\linewidth}{5NDU: nearest-residue view.}\hfill
\panelsubcaption{0.48\linewidth}{5NDU: minimum heavy-atom distances.}
\end{minipage}
\caption{\textbf{Local Ligand--Receptor Geometry.}
Structural views and minimum heavy-atom distances
to the six nearest receptor residues for the first sample from
3RFM (top) and 5NDU (bottom). Lines connect nearest atom pairs,
not chemical bonds. Short distances in the 5NDU example indicate
steric overlaps.}
\label{fig:generated-contacts}
\end{figure}

\noindent\textbf{Ligand--Receptor Geometry.}
Figure~\ref{fig:generated-contacts} shows minimum
heavy-atom distances to nearby receptor residues.
Figure~\ref{fig:trajectory-progress} tracks these distances
for a fixed set of residues, together with the root-mean-square
coordinate displacement at each Euler step.

\begin{figure}[p]
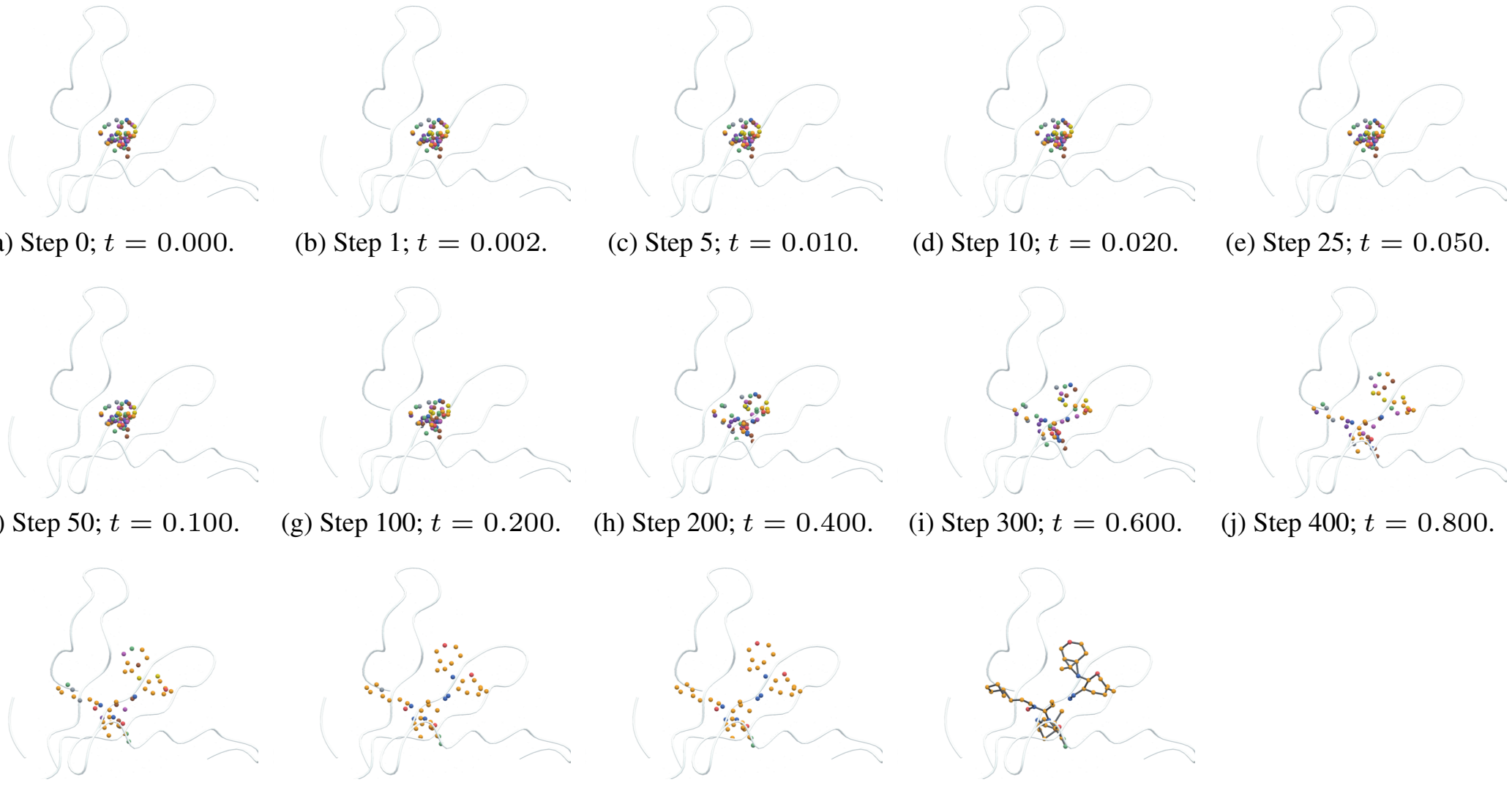

\centering
\svgfigurepanel{0.192\linewidth}{selected/panels/trajectory_3rfm_1_01.png}{Step 0; $t=0.000$.}\hfill
\svgfigurepanel{0.192\linewidth}{selected/panels/trajectory_3rfm_1_02.png}{Step 1; $t=0.002$.}\hfill
\svgfigurepanel{0.192\linewidth}{selected/panels/trajectory_3rfm_1_03.png}{Step 5; $t=0.010$.}\hfill
\svgfigurepanel{0.192\linewidth}{selected/panels/trajectory_3rfm_1_04.png}{Step 10; $t=0.020$.}\hfill
\svgfigurepanel{0.192\linewidth}{selected/panels/trajectory_3rfm_1_05.png}{Step 25; $t=0.050$.}\par\smallskip
\svgfigurepanel{0.192\linewidth}{selected/panels/trajectory_3rfm_1_06.png}{Step 50; $t=0.100$.}\hfill
\svgfigurepanel{0.192\linewidth}{selected/panels/trajectory_3rfm_1_07.png}{Step 100; $t=0.200$.}\hfill
\svgfigurepanel{0.192\linewidth}{selected/panels/trajectory_3rfm_1_08.png}{Step 200; $t=0.400$.}\hfill
\svgfigurepanel{0.192\linewidth}{selected/panels/trajectory_3rfm_1_09.png}{Step 300; $t=0.600$.}\hfill
\svgfigurepanel{0.192\linewidth}{selected/panels/trajectory_3rfm_1_10.png}{Step 400; $t=0.800$.}\par\smallskip
\svgfigurepanel{0.192\linewidth}{selected/panels/trajectory_3rfm_1_11.png}{Step 450; $t=0.900$.}\hfill
\svgfigurepanel{0.192\linewidth}{selected/panels/trajectory_3rfm_1_12.png}{Step 475; $t=0.950$.}\hfill
\svgfigurepanel{0.192\linewidth}{selected/panels/trajectory_3rfm_1_13.png}{Step 490; $t=0.980$.}\hfill
\svgfigurepanel{0.192\linewidth}{selected/panels/trajectory_3rfm_1_14.png}{Step 500; $t=1.000$.}\hfill\makebox[0.192\linewidth]{}\par
\caption{\textbf{Generative Trajectory for 3RFM (Sample 1).} Fourteen recorded states from initialisation to completion of 500 Euler steps, read from left to right and top to bottom. Intermediate atom identities are provisional; bonds are displayed only at the terminal state. The reconstructed terminal graph contains one connected component.}
\label{fig:trajectory-1}
\end{figure}

\noindent\textbf{Generative Trajectories.}
Figures~\ref{fig:trajectory-1}--\ref{fig:trajectory-6}
show fourteen recorded sampler states per trajectory, from
Gaussian initialisation to the final reconstructed structure.
The receptor frame and camera remain fixed. Intermediate atom
identities are assigned by taking the argmax over atom-feature
channels, with bonds reconstructed only at the terminal state.
The integration time $t$ is a generative variable, not physical
time.

\clearpage

\clearpage

\begin{figure}[p]
\centering
\figurepanel{\linewidth}{}{selected/progress_3rfm_compact.pdf}{3RFM: draw 1.}\par\smallskip
\figurepanel{\linewidth}{}{selected/progress_5ndu_compact.pdf}{5NDU: draw 1.}
\caption{\textbf{Evolution of Receptor Proximity and Coordinate Updates.}
For the first sample from each pocket, the left
panels show minimum heavy-atom distances to twelve receptor
residues selected by terminal-state proximity and tracked
throughout integration. Colours saturate above 8\,\AA{}.
The right panels show the root-mean-square ligand coordinate
displacement at each Euler step.}
\label{fig:trajectory-progress}
\end{figure}
\clearpage

\begin{figure}[p]
\centering
\svgfigurepanel{0.192\linewidth}{selected/panels/trajectory_5ndu_1_01.png}{Step 0; $t=0.000$.}\hfill
\svgfigurepanel{0.192\linewidth}{selected/panels/trajectory_5ndu_1_02.png}{Step 1; $t=0.002$.}\hfill
\svgfigurepanel{0.192\linewidth}{selected/panels/trajectory_5ndu_1_03.png}{Step 5; $t=0.010$.}\hfill
\svgfigurepanel{0.192\linewidth}{selected/panels/trajectory_5ndu_1_04.png}{Step 10; $t=0.020$.}\hfill
\svgfigurepanel{0.192\linewidth}{selected/panels/trajectory_5ndu_1_05.png}{Step 25; $t=0.050$.}\par\smallskip
\svgfigurepanel{0.192\linewidth}{selected/panels/trajectory_5ndu_1_06.png}{Step 50; $t=0.100$.}\hfill
\svgfigurepanel{0.192\linewidth}{selected/panels/trajectory_5ndu_1_07.png}{Step 100; $t=0.200$.}\hfill
\svgfigurepanel{0.192\linewidth}{selected/panels/trajectory_5ndu_1_08.png}{Step 200; $t=0.400$.}\hfill
\svgfigurepanel{0.192\linewidth}{selected/panels/trajectory_5ndu_1_09.png}{Step 300; $t=0.600$.}\hfill
\svgfigurepanel{0.192\linewidth}{selected/panels/trajectory_5ndu_1_10.png}{Step 400; $t=0.800$.}\par\smallskip
\svgfigurepanel{0.192\linewidth}{selected/panels/trajectory_5ndu_1_11.png}{Step 450; $t=0.900$.}\hfill
\svgfigurepanel{0.192\linewidth}{selected/panels/trajectory_5ndu_1_12.png}{Step 475; $t=0.950$.}\hfill
\svgfigurepanel{0.192\linewidth}{selected/panels/trajectory_5ndu_1_13.png}{Step 490; $t=0.980$.}\hfill
\svgfigurepanel{0.192\linewidth}{selected/panels/trajectory_5ndu_1_14.png}{Step 500; $t=1.000$.}\hfill\makebox[0.192\linewidth]{}\par
\caption{\textbf{Generative Trajectory for 5NDU (Sample 1).} Fourteen recorded states under the visualisation conventions of Figure~\ref{fig:trajectory-1}. The reconstructed terminal graph contains four connected components.}
\label{fig:trajectory-2}
\end{figure}
\clearpage

\begin{figure}[p]
\centering
\svgfigurepanel{0.192\linewidth}{selected/panels/trajectory_3rfm_2_01.png}{Step 0; $t=0.000$.}\hfill
\svgfigurepanel{0.192\linewidth}{selected/panels/trajectory_3rfm_2_02.png}{Step 1; $t=0.002$.}\hfill
\svgfigurepanel{0.192\linewidth}{selected/panels/trajectory_3rfm_2_03.png}{Step 5; $t=0.010$.}\hfill
\svgfigurepanel{0.192\linewidth}{selected/panels/trajectory_3rfm_2_04.png}{Step 10; $t=0.020$.}\hfill
\svgfigurepanel{0.192\linewidth}{selected/panels/trajectory_3rfm_2_05.png}{Step 25; $t=0.050$.}\par\smallskip
\svgfigurepanel{0.192\linewidth}{selected/panels/trajectory_3rfm_2_06.png}{Step 50; $t=0.100$.}\hfill
\svgfigurepanel{0.192\linewidth}{selected/panels/trajectory_3rfm_2_07.png}{Step 100; $t=0.200$.}\hfill
\svgfigurepanel{0.192\linewidth}{selected/panels/trajectory_3rfm_2_08.png}{Step 200; $t=0.400$.}\hfill
\svgfigurepanel{0.192\linewidth}{selected/panels/trajectory_3rfm_2_09.png}{Step 300; $t=0.600$.}\hfill
\svgfigurepanel{0.192\linewidth}{selected/panels/trajectory_3rfm_2_10.png}{Step 400; $t=0.800$.}\par\smallskip
\svgfigurepanel{0.192\linewidth}{selected/panels/trajectory_3rfm_2_11.png}{Step 450; $t=0.900$.}\hfill
\svgfigurepanel{0.192\linewidth}{selected/panels/trajectory_3rfm_2_12.png}{Step 475; $t=0.950$.}\hfill
\svgfigurepanel{0.192\linewidth}{selected/panels/trajectory_3rfm_2_13.png}{Step 490; $t=0.980$.}\hfill
\svgfigurepanel{0.192\linewidth}{selected/panels/trajectory_3rfm_2_14.png}{Step 500; $t=1.000$.}\hfill\makebox[0.192\linewidth]{}\par
\caption{\textbf{Generative Trajectory for 3RFM (Sample 2).} Fourteen recorded states under the visualisation conventions of Figure~\ref{fig:trajectory-1}. The reconstructed terminal graph contains one connected component.}
\label{fig:trajectory-3}
\end{figure}

\begin{figure}[p]
\centering
\svgfigurepanel{0.192\linewidth}{selected/panels/trajectory_5ndu_2_01.png}{Step 0; $t=0.000$.}\hfill
\svgfigurepanel{0.192\linewidth}{selected/panels/trajectory_5ndu_2_02.png}{Step 1; $t=0.002$.}\hfill
\svgfigurepanel{0.192\linewidth}{selected/panels/trajectory_5ndu_2_03.png}{Step 5; $t=0.010$.}\hfill
\svgfigurepanel{0.192\linewidth}{selected/panels/trajectory_5ndu_2_04.png}{Step 10; $t=0.020$.}\hfill
\svgfigurepanel{0.192\linewidth}{selected/panels/trajectory_5ndu_2_05.png}{Step 25; $t=0.050$.}\par\smallskip
\svgfigurepanel{0.192\linewidth}{selected/panels/trajectory_5ndu_2_06.png}{Step 50; $t=0.100$.}\hfill
\svgfigurepanel{0.192\linewidth}{selected/panels/trajectory_5ndu_2_07.png}{Step 100; $t=0.200$.}\hfill
\svgfigurepanel{0.192\linewidth}{selected/panels/trajectory_5ndu_2_08.png}{Step 200; $t=0.400$.}\hfill
\svgfigurepanel{0.192\linewidth}{selected/panels/trajectory_5ndu_2_09.png}{Step 300; $t=0.600$.}\hfill
\svgfigurepanel{0.192\linewidth}{selected/panels/trajectory_5ndu_2_10.png}{Step 400; $t=0.800$.}\par\smallskip
\svgfigurepanel{0.192\linewidth}{selected/panels/trajectory_5ndu_2_11.png}{Step 450; $t=0.900$.}\hfill
\svgfigurepanel{0.192\linewidth}{selected/panels/trajectory_5ndu_2_12.png}{Step 475; $t=0.950$.}\hfill
\svgfigurepanel{0.192\linewidth}{selected/panels/trajectory_5ndu_2_13.png}{Step 490; $t=0.980$.}\hfill
\svgfigurepanel{0.192\linewidth}{selected/panels/trajectory_5ndu_2_14.png}{Step 500; $t=1.000$.}\hfill\makebox[0.192\linewidth]{}\par
\caption{\textbf{Generative Trajectory for 5NDU (Sample 2).} Fourteen recorded states under the visualisation conventions of Figure~\ref{fig:trajectory-1}. The reconstructed terminal graph contains seven connected components.}
\label{fig:trajectory-4}
\end{figure}
\clearpage

\begin{figure}[p]
\centering
\svgfigurepanel{0.192\linewidth}{selected/panels/trajectory_3rfm_3_01.png}{Step 0; $t=0.000$.}\hfill
\svgfigurepanel{0.192\linewidth}{selected/panels/trajectory_3rfm_3_02.png}{Step 1; $t=0.002$.}\hfill
\svgfigurepanel{0.192\linewidth}{selected/panels/trajectory_3rfm_3_03.png}{Step 5; $t=0.010$.}\hfill
\svgfigurepanel{0.192\linewidth}{selected/panels/trajectory_3rfm_3_04.png}{Step 10; $t=0.020$.}\hfill
\svgfigurepanel{0.192\linewidth}{selected/panels/trajectory_3rfm_3_05.png}{Step 25; $t=0.050$.}\par\smallskip
\svgfigurepanel{0.192\linewidth}{selected/panels/trajectory_3rfm_3_06.png}{Step 50; $t=0.100$.}\hfill
\svgfigurepanel{0.192\linewidth}{selected/panels/trajectory_3rfm_3_07.png}{Step 100; $t=0.200$.}\hfill
\svgfigurepanel{0.192\linewidth}{selected/panels/trajectory_3rfm_3_08.png}{Step 200; $t=0.400$.}\hfill
\svgfigurepanel{0.192\linewidth}{selected/panels/trajectory_3rfm_3_09.png}{Step 300; $t=0.600$.}\hfill
\svgfigurepanel{0.192\linewidth}{selected/panels/trajectory_3rfm_3_10.png}{Step 400; $t=0.800$.}\par\smallskip
\svgfigurepanel{0.192\linewidth}{selected/panels/trajectory_3rfm_3_11.png}{Step 450; $t=0.900$.}\hfill
\svgfigurepanel{0.192\linewidth}{selected/panels/trajectory_3rfm_3_12.png}{Step 475; $t=0.950$.}\hfill
\svgfigurepanel{0.192\linewidth}{selected/panels/trajectory_3rfm_3_13.png}{Step 490; $t=0.980$.}\hfill
\svgfigurepanel{0.192\linewidth}{selected/panels/trajectory_3rfm_3_14.png}{Step 500; $t=1.000$.}\hfill\makebox[0.192\linewidth]{}\par
\caption{\textbf{Generative Trajectory for 3RFM (Sample 3).} Fourteen recorded states under the visualisation conventions of Figure~\ref{fig:trajectory-1}. The reconstructed terminal graph contains one connected component.}
\label{fig:trajectory-5}
\end{figure}

\begin{figure}[p]
\centering
\svgfigurepanel{0.192\linewidth}{selected/panels/trajectory_5ndu_3_01.png}{Step 0; $t=0.000$.}\hfill
\svgfigurepanel{0.192\linewidth}{selected/panels/trajectory_5ndu_3_02.png}{Step 1; $t=0.002$.}\hfill
\svgfigurepanel{0.192\linewidth}{selected/panels/trajectory_5ndu_3_03.png}{Step 5; $t=0.010$.}\hfill
\svgfigurepanel{0.192\linewidth}{selected/panels/trajectory_5ndu_3_04.png}{Step 10; $t=0.020$.}\hfill
\svgfigurepanel{0.192\linewidth}{selected/panels/trajectory_5ndu_3_05.png}{Step 25; $t=0.050$.}\par\smallskip
\svgfigurepanel{0.192\linewidth}{selected/panels/trajectory_5ndu_3_06.png}{Step 50; $t=0.100$.}\hfill
\svgfigurepanel{0.192\linewidth}{selected/panels/trajectory_5ndu_3_07.png}{Step 100; $t=0.200$.}\hfill
\svgfigurepanel{0.192\linewidth}{selected/panels/trajectory_5ndu_3_08.png}{Step 200; $t=0.400$.}\hfill
\svgfigurepanel{0.192\linewidth}{selected/panels/trajectory_5ndu_3_09.png}{Step 300; $t=0.600$.}\hfill
\svgfigurepanel{0.192\linewidth}{selected/panels/trajectory_5ndu_3_10.png}{Step 400; $t=0.800$.}\par\smallskip
\svgfigurepanel{0.192\linewidth}{selected/panels/trajectory_5ndu_3_11.png}{Step 450; $t=0.900$.}\hfill
\svgfigurepanel{0.192\linewidth}{selected/panels/trajectory_5ndu_3_12.png}{Step 475; $t=0.950$.}\hfill
\svgfigurepanel{0.192\linewidth}{selected/panels/trajectory_5ndu_3_13.png}{Step 490; $t=0.980$.}\hfill
\svgfigurepanel{0.192\linewidth}{selected/panels/trajectory_5ndu_3_14.png}{Step 500; $t=1.000$.}\hfill\makebox[0.192\linewidth]{}\par
\caption{\textbf{Generative Trajectory for 5NDU (Sample 3).} Fourteen recorded states under the visualisation conventions of Figure~\ref{fig:trajectory-1}. The reconstructed terminal graph contains one connected component.}
\label{fig:trajectory-6}
\end{figure}
\clearpage

\end{document}